\documentclass[10pt,twocolumn,letterpaper]{article}

\usepackage[pagenumbers]{cvpr} 

\usepackage{multirow}
\usepackage{booktabs} 
\usepackage{amsmath,amssymb}  
\usepackage{graphicx}
\usepackage{cuted}
\usepackage{capt-of}
\usepackage{algorithm}
\usepackage{algpseudocode}
\usepackage{etoc}
\usepackage{gensymb}
\usepackage{makecell}
\usepackage{dsfont}
\usepackage[accsupp]{axessibility}

\renewcommand{\paragraph}[1]{\vspace{.5em}\noindent\textbf{#1.}}

\usepackage{xspace}
\newcommand{\ours}{PreFlight\xspace}

\definecolor{cvprblue}{rgb}{0.21,0.49,0.74}
\usepackage[pagebackref,breaklinks,colorlinks,allcolors=cvprblue]{hyperref}

\def\confName{CVPR}
\def\confYear{2027}

\title{\ours: Agent Review and Inference-Time Guidance for Frozen Vision-Language-Action Policies}

\author{%
Dongting Li\textsuperscript{1,2},\enspace
Zipeng Ye\textsuperscript{1}\thanks{Corresponding author.},\enspace
Yuchen Xie\textsuperscript{1}\\[3pt]
\normalsize
\textsuperscript{1}Meituan\quad
\textsuperscript{2}Tsinghua University
}

\begin{document}
\maketitle
\begin{abstract}
Vision-language-action (VLA) policies provide reusable motor skills, yet local spatial choices---specifically where to initiate an approach and when to terminate corrective motions---often govern manipulation success. We introduce \ours, a training-free interface that couples an agent's tool-grounded spatial reasoning with frozen VLA action sampling. \ours encodes target identity, task phase, and action indices into a structured reference, which a policy-specific adapter translates into spatial cost functions or waypoint constraints prior to executing a short action prefix. This architecture yields auditable execution traces that explicitly link high-level spatial selections to low-level environment commands. Evaluated across three manipulation benchmarks under a 10-pair-per-task protocol, \ours (instantiated with GPT-Astra-Medium) achieves 472/500 (94.4\%) on RoboTwin, 283/540 (52.4\%) on RoboDojo, and 240/320 (75.0\%) on RoboCasa365, performing competitively against standard benchmark baselines while exhibiting distinct, complementary task-level failure profiles. In paired comparisons against native VLA rollouts, repeated evaluations on RoboCasa365 confirm that single-round aggregate differences remain within baseline stochasticity. Crucially, a diagnostic evaluation on 16 native-failure states reveals that resampling the frozen policy six times recovers successful trajectories in 10 states (a 62.5\% hindsight best-of-six oracle rate, rather than an online score). Together, our interface, execution traces, and oracle diagnostic demonstrate how explicit spatial priors can steer a frozen controller without retraining, while pinpointing inference-time intervention selection as the primary bottleneck for future test-time scaling.
\end{abstract}    
\section{Introduction}
\label{sec:intro}
Vision-language-action (VLA) policies connect language and visual observations to reusable robot behavior. Large robot datasets and generalist architectures have expanded their task and embodiment coverage~\cite{preflight_lingbot,preflight_xr1}. Within a scene, however, task completion often hinges on a local spatial decision: a gripper may approach the correct object yet miss its graspable part, or an approach-phase correction may erroneously persist into a lifting phase that should defer to the learned controller. Such failure modes motivate an interface for steering an existing motor skill without retraining the policy.

Language agents offer complementary capabilities: they can query perception, localize object parts, and revise decisions after observing execution~\cite{preflight_saycan,preflight_codeaspolicies,preflight_innermonologue,preflight_agp}. Visual prompting and geometric tools further translate these decisions into regions, keypoints, and motion references~\cite{preflight_voxposer,preflight_moka,preflight_rekep}. For local manipulation control, the essential instruction is compact: approach a specific surface with a designated arm, then reconsider the target at the next phase. Bridging this high-level intent to a frozen VLA requires translating spatial references into the policy's native action representation with explicit temporal boundaries.

\begin{figure*}[t]
\centering
\includegraphics[width=\textwidth]{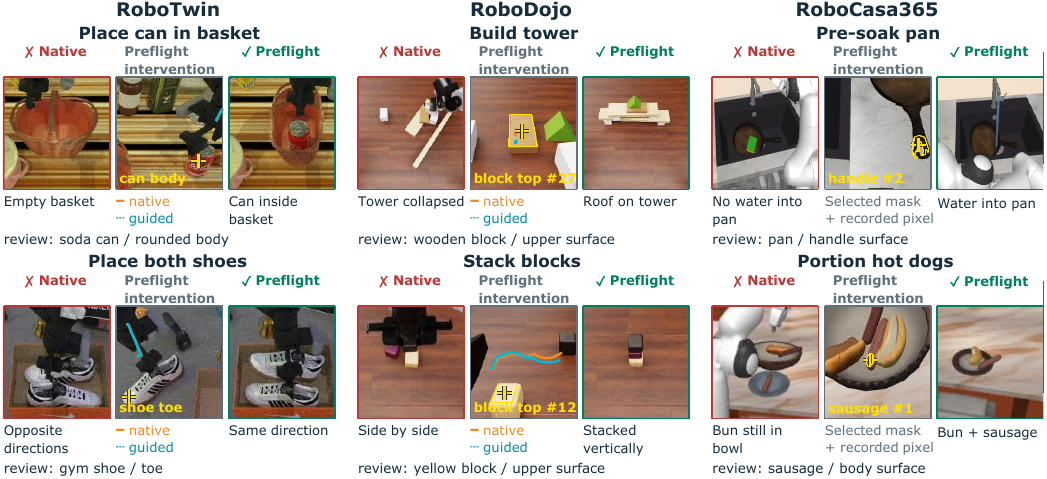}
\caption{\textbf{Selected paired manipulation examples.} Two tasks per benchmark from \ours-only wins (\texttt{can-in-basket} uses the separate V1 rerun in Table~\ref{tab:diag_twin_repeat}; others use Tables~\ref{tab:robotwin}--\ref{tab:robocasa365}). Each triplet shows the native outcome snapshot, a real \ours observation at an executed intervention, and the \ours outcome for the same registered instance. Yellow crosses and contours denote recorded target pixels and selected masks, alongside abbreviated agent receipts. Orange solid and cyan dashed curves project the native proposal and admitted guided prefix (nominal command/TCP paths; RoboCasa365 shows target pixels/masks only). Borders and $\times$/$\checkmark$ indicate evaluator failure/success. Full tables report both paired wins and losses across all tasks.}
\label{fig:teaser}
\end{figure*}

Diffusion and flow policies generate action chunks through iterative refinement~\cite{preflight_diffusionpolicy}. Existing test-time methods steer this process via language-generated losses, visual rewards, or action-coherence objectives~\cite{preflight_ldus,preflight_vls,preflight_acg}. Crucially, a spatial correction also requires a bounded temporal scope: pulling a predicted gripper trajectory toward a mug handle assists during approach, but impedes lifting once the grasp closes. Target identity, active task phase, and the conditioned indices of the action chunk must therefore be jointly aligned.

\ours formalizes these choices as a structured spatial reference. Given visual tool outputs, the agent selects a task-relevant target, and the host grounds it in the controller frame while assigning the supported arm, task phase, and action indices. A policy-specific adapter then either differentiates a spatial cost through the sampler's clean-action estimate or conditions selected action entries on a target waypoint, leaving the frozen policy to synthesize the remaining motion structure. The host validates and executes a short action prefix before acquiring a fresh observation for subsequent review, seamlessly falling back to native continuation whenever guidance is unnecessary or rejected.

Our work makes three primary contributions:
\begin{itemize}
    \item \textbf{Phase-Scoped Spatial Interface:} We introduce a structured reference and adapter mechanism that bridges high-level agent spatial judgment to frozen VLA sampling across both end-effector and joint-action spaces without policy retraining.
    \item \textbf{Auditable Execution Traces:} We establish an inspectable intervention pipeline that explicitly decouples agent reviews, accepted references, and environment-level command modifications, enabling fine-grained diagnosis of test-time steering.
    \item \textbf{Empirical \& Oracle Headroom Analysis:} Through multi-benchmark evaluations and resampling diagnostics, we quantify both the complementary task-level behavior of spatial interventions and the substantial latent success rate recoverable from frozen policies.
\end{itemize}

We evaluate \ours across RoboTwin, RoboDojo, and RoboCasa365~\cite{preflight_robotwin2,preflight_robodojo,preflight_robocasa365}. Under a 10-pair-per-task protocol, \ours (instantiated with GPT-Astra-Medium) achieves 472/500 (94.4\%) on RoboTwin, 283/540 (52.4\%) on RoboDojo, and 240/320 (75.0\%) on RoboCasa365, performing competitively against standard benchmark baselines while exhibiting distinct, complementary task-level failure profiles. In paired comparisons against native VLA rollouts, multi-run baselines on RoboCasa365 confirm that single-round aggregate differences sit within baseline stochasticity, whereas execution traces show how interventions reshape closed-loop trajectories. Furthermore, a diagnostic study on 16 native-failure states demonstrates that six-sample resampling recovers successful trajectories in 10 states (a 62.5\% hindsight best-of-six oracle rate, Sec.~\ref{sec:selection}). Together, these findings establish an auditable foundation for test-time spatial steering and identify adaptive intervention selection---knowing when to defer to native execution versus when and how to intervene---as the central challenge for future work.
\section{Related Work}
\label{sec:related}

\paragraph{Generalist robot policies.}
Large-scale robot datasets and generalist architectures have significantly expanded cross-task and cross-embodiment manipulation capabilities. Within this paradigm, diffusion policies and flow-matching models synthesize continuous action chunks via iterative denoising or velocity-field integration~\cite{preflight_diffusionpolicy}. Rather than updating policy weights or scaling pretraining~\cite{preflight_lingbot,preflight_xr1}, \ours operates on frozen task-adapted controllers during inference, relying on pretrained perception and reviewer models alongside lightweight benchmark adapters.

\paragraph{Language agents and spatial grounding.}
Embodied language models and agentic frameworks connect high-level reasoning to situated robot plans, executable code, and closed-loop failure recovery~\cite{new26_palme,preflight_saycan,preflight_codeaspolicies,preflight_innermonologue,preflight_agp}. To express fine-grained geometry, visual prompting and keypoint methods translate spatial intent into value maps, visual marks, or relational constraints~\cite{preflight_voxposer,preflight_moka,preflight_rekep}. Motivated by these representations, \ours distills spatial decisions into a compact, RGB-D-grounded reference (using calibrated depth and segmentation such as SAM~2~\cite{preflight_sam2}) with explicit temporal scope over the frozen VLA's action chunk (Sec.~\ref{sec:adapters}).

\paragraph{Inference-time guidance.}
Sampling-time guidance steers pretrained generative models without retraining~\cite{new26_ddim,new26_diffuser,new26_dps}. In robot learning, recent methods guide diffusion or flow-based VLA policies using language-generated losses, vision-language rewards, or action-coherence objectives~\cite{preflight_ldus,preflight_vls,preflight_acg}. Whereas these approaches focus on designing specific guidance objectives, \ours formalizes the execution contract between a tool-grounded spatial decision and the native sampler---specifying target identity, coordinate frame, task phase, and temporal support alongside an auditable trace of issued commands. Accordingly, our experiments evaluate this interface directly against native policies to isolate the closed-loop effect of structured spatial interventions.

\paragraph{Execution feedback and memory.}
Closed-loop manipulation systems leverage execution histories and failure summaries to revise downstream actions~\cite{preflight_innermonologue,preflight_agp,new26_reflect}, while structured state trackers monitor task progress over long horizons~\cite{preflight_fwm,preflight_most}. \ours exposes configurable episode context---ranging from recent visual observations to active target and phase records---to each reviewer, linking issued references to subsequent observations via an optional intervention ledger. We instantiate benchmark-appropriate history views in our evaluations, leaving systematic ablations of long-horizon memory structures to future work.
\section{\ours}
\label{sec:method}
\ours connects an agent's local spatial decision to a frozen generative action policy. Each control cycle comprises three stages: (i) a review module selects a spatial reference and its temporal scope; (ii) a policy-specific adapter conditions native action sampling; and (iii) the host validates and executes a short action prefix before acquiring a new observation for the next decision. We formalize the common interface below and detail the evaluated adapters in Sec.~\ref{sec:adapters}.

\subsection{From observations to a scoped reference}
Let $o_t=(I_t,D_t,q_t)$ denote the visual observations, optional depth map, and proprioceptive state at step $t$, and let $\ell$ be the language instruction. A frozen policy generates a native candidate chunk
\begin{equation}
A_t^0=\mathcal{S}_\theta(o_t,\ell;\epsilon_t)\in\mathbb{R}^{H\times d},
\label{eq:candidate}
\end{equation}
where $H$ is the prediction horizon, $d$ is the action dimension, and $\epsilon_t$ is the initial sampler noise. The host retains $A_t^0$ as an immediate fallback while evaluating spatial guidance.

\begin{figure*}[t]
\centering
\includegraphics[width=\textwidth]{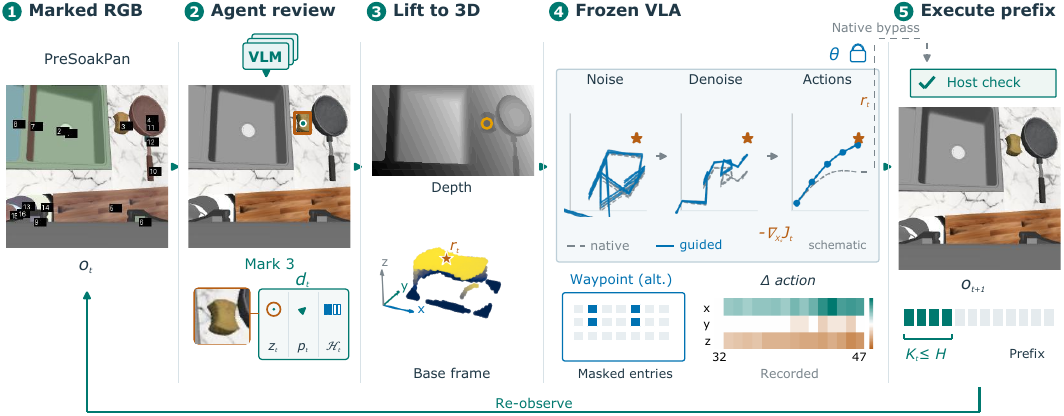}
\caption{\textbf{Overview of \ours: review, ground, guide, and execute.} \textbf{Left to right:} The agent reviews a Set-of-Mark observation, selects a target region (mark 3, sponge body), and outputs a scoped reference $d_t$ specifying target identity, task phase, and conditioned action indices. Camera calibration and depth lift the selected surface to a 3D reference $r_t$ in the controller base frame. With policy weights $\theta$ frozen, spatial-cost guidance updates the noisy action tensor along $-\nabla_{X_s}J_t$ through the clean-action estimate and differentiable spatial decoder $F_b$ (including forward kinematics for joint-space policies). Schematic gray dashed and blue solid curves illustrate native versus guided sampling toward the target; the waypoint inset illustrates the alternative masked inpainting adapter. The host validates frame, bounds, and phase compatibility before executing a short prefix of $K_t \le H$ actions, bypassing guidance to retain native continuation whenever rejected or gated off. \textbf{Bottom right:} Example rollout trace from RoboCasa365 (\texttt{PreSoakPan}, $t=32 \rightarrow 48$) showing the resulting end-effector translation command shifts ($\Delta x, \Delta y, \Delta z$) between issued and native actions.}
\label{fig:method}
\end{figure*}

The review interface combines agent reasoning with host-side structural grounding:
\begin{equation}
d_t=\mathcal{A}(o_t,\ell,M_t,C_t)=(z_t,p_t,r_t,\mathcal{H}_t,m_t,\lambda_t).
\label{eq:review}
\end{equation}
Here $z_t$ identifies the target object or part, $p_t$ denotes the active task phase, and $r_t$ is a grounded point or waypoint sequence in a declared coordinate frame. The index set $\mathcal{H}_t \subseteq \{1,\dots,H\}$ specifies which action steps are conditioned, $m_t$ toggles guidance versus native continuation, and $\lambda_t$ controls guidance strength. The host supplies action-space metadata and admissible bounds so the agent does not need to predict low-level controller parameters directly. Episode state $M_t$ summarizes recent interaction history, while candidate-aware review can optionally inspect an interpretable projection $C_t=\Phi(A_t^0)$ of the native proposal (with $C_t=\varnothing$ in observation-only mode).

\subsection{Tool-grounded spatial intent}
\label{sec:review}
To ground language intent in the scene, the agent selects a task-relevant region from visual prompts or segmentation masks. When calibrated depth is available, the adapter lifts a selected pixel $u=(u_x,u_y,1)^\top$ into metric controller coordinates via
\begin{equation}
\begin{bmatrix}r_t\\1\end{bmatrix}
=T_{b\leftarrow c}
\begin{bmatrix}D_t(u)K_c^{-1}u\\1\end{bmatrix},
\label{eq:ground}
\end{equation}
where $K_c$ is the camera intrinsic matrix and $T_{b\leftarrow c}$ transforms camera coordinates to the controller base frame (aggregating over valid region pixels where supported). RGB-only adapters instead map 2D image references directly through their policy-specific coordinate interfaces without Eq.~\eqref{eq:ground}.

Because spatial constraints are phase-dependent, $p_t$ bounds when a reference remains active: an approach target guides pre-grasp motion, whereas closure, lifting, or placement triggers either a refreshed reference or a return to native control. Our evaluated adapters enforce deterministic, task-specific phase gates rather than a learned phase classifier. Prior to conditioning, the host verifies frame declarations, physical units, active arm assignment, numerical finiteness, phase eligibility, and workspace displacement bounds to guarantee controller compatibility.

\subsection{Guidance during action sampling}
\label{sec:guidance}
With policy weights $\theta$ frozen, the adapter steers the action tensor during iterative sampling via one of two mechanisms depending on the underlying policy interface.

\paragraph{Spatial-cost guidance.}
For flow-based samplers running from noise time $s=1$ to $s=0$ with predicted velocity $v_\theta(X_s,s,o_t,\ell)$, we compute a local clean-action estimate by stopping gradients through the backbone:
\begin{equation}
\widehat{A}_s=X_s-s\,\operatorname{sg}\!\left[v_\theta(X_s,s,o_t,\ell)\right].
\end{equation}
A differentiable decoder $F_b$ maps native actions to 3D positions in the reference frame for benchmark $b$ (incorporating denormalization, action decoding, and forward kinematics for joint-action policies). The spatial objective penalizes deviation from $r_{t,h}$ over conditioned indices $\mathcal{H}_t$:
\begin{equation}
J_t(\widehat{A}_s)=\sum_{h\in\mathcal{H}_t}w_h
\left\|P_b\big(F_b(\widehat{A}_s)_h-r_{t,h}\big)\right\|_2^2,
\label{eq:cost}
\end{equation}
where $w_h$ weights step $h$ and $P_b$ selects or weights spatial axes. In descending sampling time, the guided update step becomes
\begin{equation}
X_{s-\Delta s}=X_s-\Delta s\left[v_\theta(X_s,s,o_t,\ell)+
\lambda_{t,s}\nabla_{X_s}J_t(\widehat{A}_s)\right].
\label{eq:flow}
\end{equation}
Gradient updates are masked to active action dimensions and sampling steps, while subsequent network evaluations propagate these local adjustments coherently across the remaining chunk.

\paragraph{Waypoint conditioning.}
For policies supporting direct trajectory inpainting, the adapter clamps selected tensor entries to a normalized reference tensor $R_t$ under binary mask $B_t$ using the sampler's forward noise schedule $(\alpha_s,\sigma_s)$:
\begin{equation}
X_s\leftarrow(1-B_t)\odot X_s+
B_t\odot\big[\alpha_s R_t+\sigma_s\epsilon_t\big],
\label{eq:inpaint}
\end{equation}
where $\odot$ denotes elementwise multiplication (with $\alpha_s=1-s$ and $\sigma_s=s$ under linear flow interpolation). The frozen policy synthesizes the unmasked entries conditioned on these anchored waypoints.

\subsection{Selective execution and auditable traces}
\label{sec:admission}
After sampling, the host validates the guided chunk $A_t^g$ against native action limits and selects the executed policy output:
\begin{equation}
A_t^{\mathrm{sel}}=\begin{cases}
A_t^g,&\text{if enabled and valid},\\
A_t^0,&\text{otherwise}.
\end{cases}
\end{equation}
The environment executes a prefix of $K_t\le H$ steps before the next review query; whenever guidance is gated off or rejected, the host directly dispatches the cached native candidate $A_t^0$ without incurring extra sampling overhead.

Crucially, \ours logs structured execution records that separate four distinct stages: (1) reviewer model availability, (2) proposed spatial references, (3) host-admitted conditions, and (4) actual command deltas delivered to the controller. This separation ensures that every intervention is auditable from high-level visual selection down to low-level actuator commands. Episode state $M_t$ retains local context---such as recent frames, active target provenance, and an optional intervention ledger $(A_t^0,d_t,A_t^{\mathrm{sel}},o_{t+1})$---purely at inference time without modifying policy weights.

\subsection{Evaluated native adapters}
\label{sec:adapters}
We instantiate \ours across three distinct frozen VLA architectures and control interfaces:
\begin{itemize}
    \item \textbf{RoboTwin (LingBot-VLA):} End-effector action space with RGB-only target grounding and masked waypoint conditioning (Eq.~\eqref{eq:inpaint}).
    \item \textbf{RoboCasa365 (Xiaomi-Robotics-1 / XR1):} End-effector control with surface target references and differentiable point-cost guidance (Eq.~\eqref{eq:flow}).
    \item \textbf{RoboDojo ($\pi_{0.5}$):} Joint-space control combining SAM~2 segmentation masks, calibrated RGB-D lifting (Eq.~\eqref{eq:ground}), and cost gradients backpropagated through forward kinematics.
\end{itemize}
Full adapter hyperparameters, phase gates, and context configurations are detailed in Table~\ref{tab:adapters} of the supplement.
\section{Experiments}
\label{sec:experiments}
We investigate three core questions: (1) how phase-scoped spatial guidance affects manipulation completion across diverse action spaces and task taxonomies, (2) how structured spatial references propagate into low-level environment commands, and (3) what native resampling reveals about inference-time trajectory selection. We evaluate \ours under two complementary protocols: (i) a \textbf{10-pair-per-task evaluation} instantiated with \texttt{GPT-Astra-Medium} compared against official benchmark leaderboard baselines, and (ii) a \textbf{strictly paired, single-round comparison} (\texttt{Terra} configuration, 3 pairs per task) against identical frozen native VLA checkpoints to isolate closed-loop trajectory shifts and baseline stochasticity.

\subsection{Evaluation setup}
\label{sec:setup}
\paragraph{Benchmarks and policies.}
Building on standard manipulation suites~\cite{new26_libero,new26_robocasa}, we instantiate \ours across three frozen VLA backbones: LingBot-VLA on RoboTwin (50 tasks), $\pi_{0.5}$ on RoboDojo (54 tasks), and Xiaomi-Robotics-1 (XR1) on RoboCasa365 (32 tasks)~\cite{preflight_lingbot,preflight_robotwin2,preflight_robodojo,preflight_xr1,preflight_robocasa365}. Both the native and \ours arms retain each benchmark's official task evaluator, horizon, and randomized scene settings. Official leaderboard entries are cited from benchmark records to contextualize overall capability, whereas causal and variance analyses rely strictly on our paired native rollouts.

\paragraph{Protocols and metrics.}
In the \textbf{10-pair protocol} (500 RoboTwin, 540 RoboDojo, and 320 RoboCasa365 episodes), we report total completed pairs and task-group success rates alongside benchmark leaderboard baselines. In the \textbf{paired native protocol}, each registered slot pairs \ours against an unguided rollout of the identical checkpoint, reporting total successes and paired win/loss/tie (W/L/T) counts (excluding simulator initialization failures per official rules; full per-task breakdowns are provided in the supplement). Beyond terminal success, our execution logger separately records reviewer calls, host-admitted references, and modified environment commands.

\subsection{Task completion across official divisions}
\label{sec:development}
Tables~\ref{tab:robotwin}--\ref{tab:robocasa365} present our benchmark results alongside official leaderboard baselines grouped by each suite's taxonomy.

\begin{table*}[t]
\centering
\caption{\textbf{RoboTwin benchmark comparison (50 tasks).} Official leaderboard methods are grouped by training paradigm (Co-train) alongside our training-free \ours evaluation (10 pairs/task, GPT-Astra-Medium) and strictly paired native LingBot-VLA rollout (3 pairs/task). Our evaluation uses the harder \texttt{Randomized} setting.}
\label{tab:robotwin}
\footnotesize\setlength{\tabcolsep}{6pt}
\begin{tabular}{llcccc}
\toprule
\textbf{Method} & \textbf{Type / Contributor} & \textbf{Depth} & \textbf{Average} & \textbf{Clean $\rightarrow$ Random} & \textbf{Clean $\rightarrow$ Clean} \\
\midrule
CloudRobo-WM & Co-train (CloudRobo Team) & $\times$ & 88.98\% & 82.68\% & 95.28\% \\
Awomo-0.6 & Co-train (Awomo) & $\times$ & 86.47\% & 84.78\% & 88.16\% \\
GO-3 Nano Preview & Co-train (AGIBOT) & $\times$ & 85.01\% & 81.48\% & 88.54\% \\
PrismWAM$^*$ & Co-train (THU \& NVIDIA) & $\checkmark$ & 83.67\% & 75.50\% & 91.84\% \\
PICA-WAM & Co-train (Yude Zou) & $\times$ & 82.69\% & 74.70\% & 90.68\% \\
CloudRobo-WM-Preview & Co-train (CloudRobo Team) & $\times$ & 81.95\% & 75.00\% & 88.90\% \\
MWA-Phoenix & Co-train (Anyverse \& OpenPhoenix) & $\times$ & 79.48\% & 72.42\% & 86.54\% \\
SLA & Co-train (HKUST(GZ) \& OLA) & $\times$ & 79.15\% & 72.34\% & 85.96\% \\
PatchWAM & Co-train (PatchWAM Team) & $\times$ & 79.14\% & 66.72\% & 91.56\% \\
\midrule
Native LingBot-VLA (Paired, 3-pair) & Frozen VLA (62 / 125 valid) & $\times$ & --- & 49.60\% & --- \\
\textbf{\ours (Terra) } & \textbf{Training-free (63 / 125 valid)} & $\times$ & --- & \textbf{50.40\%} & --- \\
\textbf{\ours} & \textbf{Training-free (472 / 500 pairs)} & $\times$ & --- & \textbf{94.40\%} & --- \\
\bottomrule
\end{tabular}
\end{table*}
\begin{table*}[t]
\centering
\caption{\textbf{RoboDojo benchmark comparison across the five official capability groups (54 tasks).} Leaderboard baselines report canonical / random-variant percentages (Agent entries report overall averages only). Bottom rows report our paired native $\pi_{0.5}$ vs.\ \ours rollout (161 valid pairs) and the 10-pair-per-task evaluation (540 pairs, GPT-Astra-Medium).}
\label{tab:robodojo}
\scriptsize\setlength{\tabcolsep}{4pt}
\begin{tabular}{llccccccc}
\toprule
\textbf{Method} & \textbf{Type} & \textbf{Average} & \textbf{Avg. (w/o Open)} & \textbf{Generalization} & \textbf{Precision} & \textbf{Long-Horizon} & \textbf{Memory} & \textbf{Open} \\
\midrule
Fable 5.2 & Agent & 64.90\% & --- & --- & --- & --- & --- & --- \\
WALL-OSS-1.0-lite & VLA & 42.59 / 34.97\% & 48.05 / 38.82\% & 46.66 / 37.94\% & 38.16 / 29.08\% & 49.94 / 32.25\% & 57.42 / 56.00\% & 20.76 / 19.58\% \\
Opus 5.5 & Agent & 39.40\% & --- & --- & --- & --- & --- & --- \\
VPP2 & WAM & 39.26 / 32.26\% & 47.93 / 39.31\% & 36.39 / 29.50\% & 43.03 / 35.17\% & 56.28 / 37.00\% & 56.01 / 55.56\% & 4.61 / 4.08\% \\
Era0-Preview & VLA & 38.63 / 33.52\% & 46.23 / 40.05\% & 42.55 / 36.06\% & 38.23 / 31.83\% & 48.98 / 38.42\% & 55.17 / 53.89\% & 8.21 / 7.42\% \\
Awomo-0.5 & WAM & 35.34 / 29.64\% & 38.15 / 31.33\% & 30.31 / 23.84\% & 39.65 / 33.50\% & 40.36 / 26.75\% & 42.27 / 41.22\% & 24.09 / 22.92\% \\
Simate-beta & VLA & 33.95 / 27.96\% & 40.15 / 32.82\% & 35.09 / 27.95\% & 34.35 / 26.92\% & 57.84 / 43.42\% & 33.33 / 33.00\% & 9.12 / 8.50\% \\
Rex-M1 Preview & VLA & 33.79 / 27.44\% & 40.57 / 32.78\% & 34.05 / 26.06\% & 32.82 / 23.83\% & 46.89 / 33.00\% & 48.53 / 48.22\% & 6.67 / 6.08\% \\
HWM-0 Preview & VLM+WAM & 32.81 / 27.17\% & 39.38 / 32.45\% & 27.00 / 21.11\% & 37.60 / 29.92\% & 46.02 / 32.08\% & 46.91 / 46.67\% & 6.55 / 6.08\% \\
VPP2-Preview & WAM & 31.40 / 25.62\% & 37.79 / 30.67\% & 31.34 / 24.62\% & 33.75 / 25.58\% & 35.31 / 22.17\% & 50.78 / 50.33\% & 5.83 / 5.42\% \\
InternW0-$\Delta$ & WAM & 30.77 / 23.91\% & 35.76 / 27.34\% & 30.09 / 22.78\% & 31.98 / 22.78\% & 46.29 / 29.33\% & 34.67 / 34.00\% & 10.84 / 10.17\% \\
\midrule
Native $\pi_{0.5}$ & Frozen VLA & 9.32\% (15/161) & 10.14\% (14/138) & 12.50\% (9/72) & 0.00\% (0/24) & 16.67\% (4/24) & 5.56\% (1/18) & 4.35\% (1/23) \\
\textbf{\ours (Terra)} & \textbf{Training-free} & \textbf{11.80\% (19/161)} & \textbf{13.04\% (18/138)} & \textbf{13.89\% (10/72)} & \textbf{16.67\% (4/24)} & 12.50\% (3/24) & 5.56\% (1/18) & 4.35\% (1/23) \\
\textbf{\ours} & \textbf{Training-free} & \textbf{52.41\% (283/540)} & \textbf{50.43\% (232/460)} & \textbf{47.92\% (115/240)} & \textbf{47.50\% (38/80)} & \textbf{52.50\% (42/80)} & \textbf{61.67\% (37/60)} & \textbf{63.75\% (51/80)} \\
\bottomrule
\end{tabular}
\end{table*}
\begin{table*}[t]
\centering
\caption{\textbf{RoboCasa365 benchmark comparison across official splits.} Official leaderboard models report Overall score alongside Atomic, Composite-Seen, and Composite-Unseen success rates. Our evaluation cohort covers all 32 target Composite tasks (16 Seen, 16 Unseen; no atomic tasks), reporting both paired native XR1 comparisons (96 pairs) and 10-pair evaluations (320 pairs, GPT-Astra-Medium).}
\label{tab:robocasa365}
\footnotesize\setlength{\tabcolsep}{6pt}
\begin{tabular}{llcccc}
\toprule
\textbf{Method} & \textbf{Type / Contributor} & \textbf{Overall / Composite Avg.} & \textbf{Atomic} & \textbf{Composite-Seen} & \textbf{Composite-Unseen} \\
\midrule
HexaShell & Agent (HexaFuture) & 85.6 & 91.1\% & 85.0\% & 80.0\% \\
Awomo-0.5I & WAM (Awomo-WAM Team) & 64.4 & 86.5\% & 58.8\% & 45.2\% \\
minionx & VLA (novaxbot) & 62.6 & 81.8\% & 60.0\% & 43.6\% \\
Awomo-0.5V & WAM (Awomo-WAM Team) & 62.5 & 85.0\% & 60.4\% & 39.4\% \\
Axiom-0 & VLA (Axiom Robotics) & 61.6 & 86.5\% & 59.4\% & 35.8\% \\
Paimon-0 & VLA (Primotion) & 58.1 & 79.3\% & 55.8\% & 36.7\% \\
WorldDreamer v5 & WAM (World Agents) & 57.5 & 82.0\% & 56.0\% & 31.3\% \\
Xiaomi-Robotics-1 (XR1) & VLA (Xiaomi Robotics) & 57.4 & 80.2\% & 57.1\% & 32.1\% \\
\midrule
Native XR1 & Frozen VLA (30 / 96) & 31.25\% & --- & 54.17\% (26/48) & 8.33\% (4/48) \\
\textbf{\ours (Terra)} & \textbf{Training-free (31 / 96)} & \textbf{32.29\%} & --- & 50.00\% (24/48) & \textbf{14.58\% (7/48)} \\
\textbf{\ours } & \textbf{Training-free (240 / 320)} & \textbf{75.00\%} & --- & \textbf{81.88\% (131/160)} & \textbf{68.13\% (109/160)} \\
\bottomrule
\end{tabular}
\end{table*}

\paragraph{RoboTwin (Waypoint conditioning in end-effector space).}
As shown in Table~\ref{tab:robotwin}, evaluated across all 50 tasks under the official \texttt{Randomized} setting, \ours (\texttt{GPT-Astra-Medium}, 10-pair) completes \textbf{472/500 pairs (94.40\%)}, outperforming leading co-trained leaderboard baselines on the \texttt{Clean $\rightarrow$ Random} split---including Awomo-0.6 (84.78\%) and CloudRobo-WM (82.68\%)---without policy retraining or depth input. Across the 50 tasks, \ours achieves 10/10 completion on 40 tasks, demonstrating that masked waypoint conditioning (Eq.~\eqref{eq:inpaint}) reliably anchors approach and placement geometry under randomized object layouts. Inspecting the remaining 28 failed episodes reveals a clear physical boundary: errors cluster almost exclusively on tasks demanding tight 6-DoF rotational alignment or sequential multi-object contact stability, such as \texttt{hanging\_mug} (5/10, where hook insertion requires precise wrist orientation beyond 2D pixel anchoring), \texttt{stack\_blocks\_three} (6/10), \texttt{place\_object\_scale} (6/10), and \texttt{move\_stapler\_pad} (6/10). In the strictly paired comparison on identical LingBot-VLA checkpoints (125 valid original pairs), \ours (\texttt{Terra}) and native rollout achieve 63 vs.\ 62 successes (W/L/T: 3/2/120), securing net wins on \texttt{handover\_block}, \texttt{place\_can\_basket}, and \texttt{place\_dual\_shoes} where approach target localization is critical, while tying across all 25 initialization-replacement pairs.

\paragraph{RoboDojo (FK-based spatial-cost guidance in joint space).}
Grouped by the five official capability divisions in Table~\ref{tab:robodojo}, \ours completes \textbf{283/540 pairs (52.41\%)} overall and \textbf{50.43\% (232/460)} excluding Open tasks, surpassing all VLA and world-action-model (WAM) leaderboard baselines (including WALL-OSS-1.0-lite at 42.59\% and VPP2 at 39.26\%) as well as Opus 5.5 (39.40\%). Across capability groups, \ours achieves \textbf{63.75\%} (51/80) on Open, \textbf{61.67\%} (37/60) on Memory, \textbf{52.50\%} (42/80) on Long-Horizon, \textbf{47.92\%} (115/240) on Generalization, and \textbf{47.50\%} (38/80) on Precision. Within Generalization, canonical layouts reach 64.17\% (77/120) compared to 31.67\% (38/120) on randomized layouts; severe distractor clutter and extreme pose shifts still degrade downstream grasp closure even when the initial approach target is correctly localized. Conversely, in the 161-pair native $\pi_{0.5}$ comparison (19 vs.\ 15, W/L/T: 10/6/145), \ours delivers its most decisive paired advantage in \textbf{Precision} (4 vs.\ 0, W/L/T: 4/0/20, winning on \texttt{build\_tower}, \texttt{insert\_tubes}, and \texttt{pour\_balls\_into\_vase}), confirming that backpropagating calibrated RGB-D spatial costs through forward kinematics directly resolves sub-centimeter alignment errors in joint space.

\paragraph{RoboCasa365 (Surface point-cost guidance in mobile manipulation).}
Evaluated across all 32 official target tasks in Table~\ref{tab:robocasa365} (16 Composite-Seen, 16 Composite-Unseen; no atomic tasks), \ours achieves \textbf{240/320 pairs (75.00\%)} overall, reaching \textbf{81.88\%} (131/160) on Composite-Seen and \textbf{68.13\%} (109/160) on Composite-Unseen. This improves substantially over the base Xiaomi-Robotics-1 leaderboard scores (57.1\% Seen, 32.1\% Unseen) and outperforms all VLA and WAM leaderboard entries across both composite splits, trailing only the HexaShell agent (85.0\% Seen, 80.0\% Unseen). Disaggregating task-level outcomes shows strong performance on structured kitchen workflows such as \texttt{ScrubCuttingBoard} (9/10), \texttt{SetUpCuttingStation} (6/10), and \texttt{ArrangeTea} (6/10), whereas zero-score bottlenecks arise on \texttt{RecycleBottlesByType} (0/10) and \texttt{WeighIngredients} (0/10), where success hinges on fine semantic categorization or continuous scale-feedback loops rather than static surface approach. In the 96-pair native XR1 comparison (31 vs.\ 30, W/L/T: 9/8/79), paired gains concentrate in Composite-Unseen (7 vs.\ 4, W/L/T: 5/2/41), suggesting that explicit spatial references help compensate for weaker native priors on unseen task compositions while slightly perturbing well-memorized Composite-Seen trajectories (24 vs.\ 26).

\paragraph{Cross-benchmark synthesis: mechanism and reviewer scaling.}
Synthesizing results across all three suites reveals three broader insights into test-time spatial steering:
\begin{enumerate}
    \item \textbf{Complementarity of conditioning operators:} Both 2D waypoint inpainting (RoboTwin) and differentiable 3D spatial-cost guidance (RoboDojo/RoboCasa365) steer frozen backbones without parameter updates. Waypoint clamping excels when the action space directly encodes end-effector poses under clean camera-to-workspace mappings, whereas metric 3D cost gradients via forward kinematics are essential for articulated joint-space policies requiring tight insertion tolerances.
    \item \textbf{Sensitivity to reviewer spatial grounding:} Contrasting the 3-pair \texttt{Terra} runs against the 10-pair \texttt{GPT-Astra-Medium} runs demonstrates that frozen controllers act as high-capacity motor executors whose closed-loop ceiling scales directly with the spatial precision of the upstream reviewer. When the reviewer accurately disambiguates task-relevant affordance surfaces, the frozen sampler reliably synthesizes smooth, collision-free trajectories around those anchors.
    \item \textbf{Dominance of single-stage vs.\ closed-loop contact horizons:} Spatial pre-positioning yields the largest gains on tasks governed by initial reach and alignment, whereas multi-stage tasks requiring tactile recovery or state-dependent replanning after contact remain bounded by open-loop phase gating.
\end{enumerate}

\subsection{Reading the intervention trace}
\label{sec:analyses}
Auditable execution logs decouple high-level target selection from low-level actuator modifications. In the \texttt{PreSoakPan} rollout shown in Fig.~\ref{fig:method}, selecting the sponge mask induces a spatial cost that modifies 15 of 16 end-effector translation commands during the approach prefix before phase gates restore native control at contact. Across the 96 paired RoboCasa365 episodes, \ours alters 3,426 consumed environment commands in total, with 88 of 96 episodes experiencing active command shifts (see the supplement for task-level command exposure breakdowns).

Crucially, correlating task-level command modification counts with net wins exposes a non-monotonic relationship between intervention intensity and task outcome: high command exposure does not automatically translate into higher completion. Qualitative trace inspection (detailed in the supplement) identifies two recurring regimes behind this decoupling: (i) \emph{redundant guidance}, where spatial cost pulls a trajectory toward an object surface that the native VLA was already approaching accurately, adding unnecessary perturbation; and (ii) \emph{downstream contact drift}, where an accurate pre-grasp approach succeeds initially, but post-grasp transport or placement fails after phase gates hand control back to the unguided policy. Thus, execution traces verify \emph{how} spatial intent enters control, while demonstrating why selective, state-aware gating is necessary to suppress redundant interventions.

\subsection{Stochasticity and intervention selection}
\label{sec:selection}
To quantify the upper bound of inference-time steering on frozen policies, we perform multi-sample native diagnostics across all three benchmarks (see the supplement for per-benchmark resampling plots). Across selected native-failure cohorts (six noise resamples per state), mean single-resample success versus hindsight best-of-six oracle success rises from \textbf{29.2\% to 62.5\%} on RoboCasa365 (10/16 states recovered), \textbf{7.5\% to 25.0\%} on RoboDojo (10/40 states), and \textbf{36.8\% to 73.7\%} on the 19 evaluated RoboTwin states (14/19 states). Similar to verifier-guided selection in language reasoning~\cite{new26_verifier}, these gaps confirm that valid, executable motor trajectories already reside within the frozen policy's generative support, but realizing them online requires an accurate spatial or outcome verifier.

\paragraph{Calibrating single-round variance and recovery windows.}
Running five independent native rounds (A--E) on the same 96 RoboCasa365 seeds yields pairwise net-win differences ranging from $-10$ to $+6$ (finite-sample-corrected $\text{SD} \approx 4.5$ successes, or $4.7\text{ pp}$). \ours's $+1$ single-round net gain lies at the 70th empirical percentile, confirming that small single-round aggregate shifts sit within baseline sampling noise rather than reflecting systematic degradation. Furthermore, trajectory-branching diagnostics on RoboCasa365 (detailed in the supplement) show that single-resample recovery drops sharply from 16.7\% at 10\% of the episode horizon to 13.3\% at 25\% and 5.0\% at 50\%, while offline privileged-state predictors yield modest within-state discrimination ($\text{AUC} \approx 0.48\text{--}0.63$). Together, these diagnostics pinpoint a fundamental trade-off for test-time scaling: interventions must occur early before trajectories enter unrecoverable states, yet early visual observations contain the weakest signal for verifying downstream success.

\subsection{Limitations and future work}
\label{sec:limitations}
Our evaluation has three primary boundaries. First, the strictly paired native comparisons rely on three seeds per task, which limits statistical power for fine-grained subgroup claims; expanding paired native rollouts across full 10-pair cohorts is an immediate next step. Second, because each benchmark pairs its native policy with a tailored adapter, our experiments evaluate end-to-end instantiated systems rather than isolating individual grounding or conditioning modules under a shared backbone. Finally, \ours relies on heuristic phase gates and open-loop visual review without online success verification; learning adaptive intervention triggers and closed-loop outcome verifiers represents a promising direction to bridge the observed oracle headroom.

\subsection{Failure taxonomy and spatial-temporal bottlenecks}
\label{sec:failure_taxonomy}
To understand why phase-scoped spatial guidance resolves certain manipulation bottlenecks while leaving others unsolved, we categorize residual failures across all three benchmarks into three structural regimes:

\paragraph{1. Under-constrained rotational and contact degrees of freedom.}
\ours specifies target locations via 2D image regions or 3D surface centroids, which strongly constrain translational approach trajectories ($x,y,z$) but leave end-effector orientation ($\text{SO}(3)$) and grasp force profiles entirely to the frozen VLA prior. On tasks where translational alignment is the primary bottleneck---such as \texttt{handover\_block} and \texttt{place\_can\_basket} in RoboTwin, or \texttt{insert\_tubes} in RoboDojo---pulling the gripper toward the target surface directly converts near-misses into clean grasps. Conversely, on tasks requiring coupled 6-DoF wrist articulation or delicate insertion angles, such as \texttt{hanging\_mug} (5/10 on RoboTwin) or \texttt{fasten\_screws} and \texttt{insert\_key} on RoboDojo, translating toward the target surface without explicit orientation constraints frequently results in rim collisions or premature slip.

\paragraph{2. Phase-boundary handoff and unmonitored post-grasp horizons.}
Because our adapters apply spatial guidance strictly during pre-grasp approach prefixes before handing control back to the native policy at closure, task success depends on whether the frozen controller can complete subsequent transport, alignment, and release steps autonomously. On multi-stage tasks with tight secondary constraints---such as \texttt{stack\_blocks\_three} (6/10 on RoboTwin) or \texttt{build\_tower} and \texttt{stack\_bowls\_random} on RoboDojo---auditable traces confirm that \ours frequently achieves accurate initial grasping, only for the unguided policy to tip the stack during late-stage placement. Similarly, on semantic or feedback-driven workflows like \texttt{RecycleBottlesByType} (0/10) and \texttt{WeighIngredients} (0/10) in RoboCasa365, single-shot approach guidance cannot compensate for missing closed-loop state verification during sorting or pouring.

\paragraph{3. Out-of-distribution layout shifts and perception-to-control coupling.}
Across RoboDojo's Generalization suite, completion drops by half from canonical layouts (64.17\%) to randomized layouts (31.67\%), even when calibrated RGB-D lifting provides accurate 3D target coordinates. When distractors occlude approach corridors or objects appear in unfamiliar orientations, steering a frozen policy toward a metric point can force the sampler into low-density regions of its learned action manifold, producing kinematic self-collisions or awkward wrist configurations. Together, these three failure modes explain why static approach guidance alone cannot close the remaining gap to oracle performance, reinforcing the need for multi-phase references and closed-loop execution feedback.
\section{Conclusion}
\label{sec:conclusion}
We introduced \ours, a training-free interface that connects tool-grounded spatial reasoning to frozen VLA action sampling via phase-scoped references and policy-specific adapters. Across end-effector and joint-space controllers on RoboTwin, RoboDojo, and RoboCasa365, \ours achieves strong aggregate completion under 10-pair evaluation (94.4\%, 52.4\%, and 75.0\%, respectively) while providing end-to-end auditable execution traces that separate visual target selection from actuator-level command deltas. Strictly paired rollouts and multi-round resampling diagnostics further reveal that while single-round aggregate differences sit within baseline stochasticity, localized spatial guidance yields clear gains on precision-critical tasks, and substantial latent success remains recoverable within frozen policy distributions. Bridging this selection--recovery gap by learning adaptive intervention triggers and closed-loop outcome verifiers represents a promising path toward reliable test-time scaling for generalist robot policies.

\section*{LLM Usage Statement}
We utilized large language model (LLM) tools to assist with software engineering, data verification, and manuscript preparation. Specifically, coding assistants (OpenAI Codex and Anthropic Claude Code) were used to implement and debug evaluation harnesses, audit benchmark execution logs, and aggregate episode receipts into summary tables; all reported metrics were independently verified against raw simulation records. During manuscript preparation, LLM tools were used for grammar editing, LaTeX formatting, and clarity refinement across sections. Within the proposed framework itself, a multimodal LLM serves as the spatial reviewing agent, as detailed in Sec.~\ref{sec:method}. The authors have thoroughly verified all text, citations, code, and experimental results, and take full responsibility for the content of this paper.

{
    \small
    \bibliographystyle{ieeenat_fullname}
    \bibliography{main}
}

\clearpage
\setcounter{page}{1}
\maketitlesupplementary
\appendix

\section{Native Interfaces and Profile Scope}
\label{sec:supp_interfaces}
\begin{table*}[t]
\centering
\caption{\textbf{Evaluated interface profiles across benchmarks.} Benchmark-specific adapters map the common scoped reference $d_t$ to frozen VLA sampling. FK denotes forward kinematics. Across suites, we evaluate both the 10-pair-per-task \texttt{GPT-Astra-Medium} configuration and the strictly paired 3-pair \texttt{Terra} configuration (with \texttt{V01} counter-region reset on RoboCasa365).}
\label{tab:adapters}
\footnotesize\setlength{\tabcolsep}{7pt}
\begin{tabular}{llll}
\toprule
\textbf{Benchmark} & \textbf{Frozen VLA} & \textbf{Spatial Reference \& Sampler Conditioning} & \textbf{Profile \& Evaluation Scope} \\
\midrule
\textbf{RoboTwin} & \makecell[l]{LingBot-VLA\\(EE actions)} & \makecell[l]{Registered 2D image grounding;\\waypoint inpainting} & \makecell[l]{RGB-only suite; 10-pair (\texttt{GPT-Astra-Medium})\\\& strictly paired 3-pair (\texttt{Terra})} \\
\addlinespace[4pt]
\textbf{RoboCasa365} & \makecell[l]{XR1\\(Mobile manipulation)} & \makecell[l]{Surface target reference;\\differentiable point-cost} & \makecell[l]{Counter-region reset (\texttt{V01});\\10-pair \& paired 3-pair reruns} \\
\addlinespace[4pt]
\textbf{RoboDojo} & \makecell[l]{$\pi_{0.5}$\\(Joint actions)} & \makecell[l]{SAM~2 masks + calibrated RGB-D;\\FK cost gradient} & \makecell[l]{Image-history observation view;\\10-pair \& paired 3-pair rollouts} \\
\bottomrule
\end{tabular}
\end{table*}
The common \ours interface specifies a spatial target, coordinate frame, task phase, temporal support, and guidance switch. Evaluated profiles expose task-appropriate subsets of candidate action proposals and episode memory, as summarized in Table~\ref{tab:adapters}. Across benchmarks, we evaluate two complementary reviewer instantiations: the \texttt{GPT-Astra-Medium} configuration under the 10-pair-per-task protocol, and the strictly paired \texttt{Terra} configuration (including the \texttt{V01} counter-region reset profile on RoboCasa365) under the 3-pair-per-task protocol.

\paragraph{Related tools and development scope.}
While general visual geometry models such as Depth Anything~V2 and VGGT~\cite{preflight_depthanythingv2,preflight_vggt} or motion planners such as AGP/cuRobo~\cite{preflight_agp,preflight_curobo} are compatible with our modular interface, none of these components are used in the evaluated benchmark profiles reported in the main paper.

\paragraph{Reviewer inputs and grounding boundaries.}
In RoboDojo, the reviewer receives current RGB observations and recent frame history, while SAM~2 supplies candidate segmentation masks and calibrated depth lifts selected pixels into metric controller coordinates. No profile exposes privileged simulator object poses, ground-truth rewards, or future observations to the reviewing agent; post-hoc state checks are used solely for offline reset verification. Because RoboTwin uses an RGB-only image-to-control mapping, its spatial references operate directly in normalized image/action space without metric depth reconstruction.

\paragraph{Spatial and temporal support.}
Each adapter defines its active arm, coordinate units, spatial decoder $F_b$, conditioned horizon indices $\mathcal{H}_t$, and phase-gating rules. Holding a static target point across a prefix imposes a different constraint than conditioning step-varying waypoints, and guidance strength $\lambda_t$ is calibrated jointly with each policy's native action normalization and sampling schedule. Consequently, hyperparameters are fixed per frozen profile rather than transferred numerically across backbones.

\section{Review and Execution Procedure}
\label{sec:supp_algorithm}
\begin{algorithm}[t]
\caption{\ours control loop at a policy query. A native action chunk $A_t^0$ is retained as an immediate fallback; only a valid, phase-compatible reference enables guided sampling. Host validation gates the executed prefix, and environment command deltas are logged separately from reviewer proposals.}
\label{alg:preflight}
\begin{algorithmic}[1]
\Require Observation $o_t$, instruction $\ell$, episode state $M_t$
\State Obtain native continuation $A_t^0$ and record sampler noise $\epsilon_t$
\State Refresh supported episode state $M_t$ from $o_t$
\State $C_t \gets \Phi(A_t^0)$ if candidate-aware review is enabled, else $\varnothing$
\If{review is due and reviewer service is available}
 \State Obtain agent selection and assemble scoped reference $d_t$ with host metadata
 \State Ground and validate reference $r_t$ using native tools
\Else
 \State Apply registered reference-reuse or native-continuation rule
\EndIf
\If{a valid guide is available for the active task phase $p_t$}
 \State Generate guided chunk $A_t^g$ via the registered cost or waypoint adapter
 \State $A_t^{\mathrm{sel}} \gets A_t^g$ if host compatibility checks pass, else $A_t^0$
\Else
 \State $A_t^{\mathrm{sel}} \gets A_t^0$
\EndIf
\State Execute the admitted prefix of $K_t \le H$ actions and log consumed command deltas
\State Acquire next observation $o_{t+1}$ and update episode records
\end{algorithmic}
\end{algorithm}

Algorithm~\ref{alg:preflight} decouples high-level agent review from host-side geometric grounding and safety validation. A completed reviewer call may propose no intervention ($m_t=\text{native}$), and a proposed reference may be rejected by host bounds checks prior to sampling. Execution logs distinguish reviewer service timeouts, proposed references, host-admitted conditions, and actual command deltas delivered to the controller. When guidance is gated off or rejected, the host dispatches the cached native candidate $A_t^0$ without incurring extra sampling overhead.

\section{Additional Development Diagnostics}
\label{sec:supp_diagnostics}
These diagnostics examine separate development cohorts to characterize simulator determinism, trajectory attribution boundaries, and offline candidate scoring. They are analyzed separately from the main benchmark totals.

\paragraph{RoboTwin repeatability.}
Table~\ref{tab:aa} reports repeated-native and guidance-disabled development runs under matched three-GPU allocation and resident services. Even when guidance is disabled (retaining reviewer calls while executing the cached native candidate $A_t^0$), outcomes fluctuate across runs ($9/10$ vs.\ $7/10$), underscoring the necessity of repeated baselines rather than attributing every paired discrepancy to spatial command changes.

\begin{table}[t]
\centering
\caption{\textbf{RoboTwin development repeatability study.} Ten seeds per condition with matched three-GPU allocation and resident services. Guidance off retains reviewer calls but executes the native candidate. Success is successes/episodes; W/L/T counts condition-only success, reference-A-only success, and equal outcomes. This development cohort is separate from the main comparison.}
\label{tab:aa}
\small
\begin{tabular}{lrr}
\toprule
Condition & Success & W/L/T vs. A \\
\midrule
Native VLA A & 9/10 & --- \\
Native VLA B & 7/10 & 0/2/8 \\
Full stack, guidance off & 7/10 & 0/2/8 \\
\bottomrule
\end{tabular}
\end{table}

\begin{table}[t]
\centering\small
\setlength{\tabcolsep}{3pt}
\caption{Offline early success scoring with six trajectories per complete state. AUC is trajectory-level out-of-fold discrimination; Select, Random, and Oracle are state-averaged success percentages for the highest score, uniform random choice, and hindsight best-of-six. Casa's early-block count is unspecified in the supplied result; its source-designated 32-state subset is separate from the pooled 56-state cohort. Twin is an interim snapshot (239/240 valid trajectories; selection over 39/40 complete states); the two-block row has its best reported AUC, whereas four blocks is the primary protocol. Cohorts differ from Fig.~\ref{fig:diag_headroom}. These counterfactual selections require branching/rollback and do not establish online gains.}
\begin{tabular}{lrrrr}
\toprule
Cohort / early blocks & AUC & Select & Random & Oracle \\
\midrule
Casa, all 56 / -- & .448 & 30.4 & 31.8 & 60.7 \\
Casa, subset 32 / -- & .463 & 40.6 & 39.1 & 65.6 \\
Twin, 39 / 2 & .606 & 53.9 & 51.3 & 79.5 \\
Twin, 39 / 4 (primary) & .510 & 59.0 & 51.3 & 79.5 \\
\bottomrule
\end{tabular}
\label{tab:diag_scorer}
\end{table}

\label{sec:supp_task_exposure}
\begin{table}[t]
\centering\footnotesize
\setlength{\tabcolsep}{3pt}
\caption{RoboCasa365 V01 task accounting. Each task has three valid pairs; PF and VLA are success counts. W/L/T counts paired wins/losses/ties. $\Delta a$ sums changed commands consumed by the environment across the three Preflight episodes; it is exposure, not improvement. All 32 tasks and 96 pairs are included.}
\begin{tabular}{lrrrr}
\toprule
Task & PF & VLA & W/L/T & $\Delta a$ \\ \midrule
DeliverStraw & 0 & 0 & 0/0/3 & 120 \\
GetToastedBread & 1 & 1 & 0/0/3 & 135 \\
KettleBoiling & 2 & 1 & 1/0/2 & 90 \\
LoadDishwasher & 2 & 2 & 0/0/3 & 123 \\
PackIdenticalLunches & 2 & 3 & 0/1/2 & 60 \\
PreSoakPan & 1 & 0 & 1/0/2 & 99 \\
PrepareCoffee & 0 & 0 & 0/0/3 & 128 \\
RinseSinkBasin & 2 & 3 & 0/1/2 & 60 \\
ScrubCuttingBoard & 2 & 1 & 2/1/0 & 87 \\
SearingMeat & 3 & 3 & 0/0/3 & 170 \\
SetUpCuttingStation & 0 & 1 & 0/1/2 & 180 \\
StackBowlsCabinet & 3 & 3 & 0/0/3 & 56 \\
SteamInMicrowave & 0 & 2 & 0/2/1 & 60 \\
StirVegetables & 1 & 1 & 0/0/3 & 105 \\
StoreLeftoversInBowl & 2 & 2 & 0/0/3 & 75 \\
WashLettuce & 3 & 3 & 0/0/3 & 240 \\
ArrangeBreadBasket & 1 & 0 & 1/0/2 & 88 \\
ArrangeTea & 1 & 0 & 1/0/2 & 102 \\
BreadSelection & 0 & 0 & 0/0/3 & 165 \\
CategorizeCondiments & 0 & 0 & 0/0/3 & 142 \\
CuttingToolSelection & 0 & 0 & 0/0/3 & 299 \\
GarnishPancake & 1 & 1 & 1/1/1 & 60 \\
GatherTableware & 0 & 0 & 0/0/3 & 111 \\
HeatKebabSandwich & 0 & 0 & 0/0/3 & 84 \\
MakeIceLemonade & 1 & 1 & 0/0/3 & 44 \\
PanTransfer & 0 & 0 & 0/0/3 & 75 \\
PortionHotDogs & 1 & 0 & 1/0/2 & 45 \\
RecycleBottlesByType & 0 & 0 & 0/0/3 & 60 \\
SeparateFreezerRack & 1 & 1 & 0/0/3 & 45 \\
WaffleReheat & 1 & 0 & 1/0/2 & 125 \\
WashFruitColander & 0 & 1 & 0/1/2 & 60 \\
WeighIngredients & 0 & 0 & 0/0/3 & 133 \\
\midrule
Total & 31 & 30 & 9/8/79 & 3426 \\
\bottomrule
\end{tabular}
\label{tab:diag_casa_tasks}
\end{table}

\begin{table}[t]
\centering\small
\setlength{\tabcolsep}{3pt}
\caption{Independent RoboTwin V1 reevaluation versus the main evaluation. PF and VLA are success counts. Original and replacement cohorts remain separate. V1 has one invalid pair in each cohort, so denominators differ; no observations are pooled and the main results are unchanged. Matching aggregate success counts do not imply identical episode outcomes.}
\begin{tabular}{lrrrr}
\toprule
Evaluation / cohort & Valid & PF & VLA & W/L/T \\
\midrule
Main / original & 125 & 63 & 62 & 3/2/120 \\
V1 repeat / original & 124 & 63 & 62 & 3/2/119 \\
Main / replacement & 25 & 15 & 15 & 0/0/25 \\
V1 repeat / replacement & 24 & 15 & 15 & 0/0/24 \\
\bottomrule
\end{tabular}

\label{tab:diag_twin_repeat}
\end{table}

\begin{table}[htbp]
\centering\scriptsize\setlength{\tabcolsep}{3pt}
\caption{\textbf{Paired RoboCasa365 V01 reruns (Rounds B--F).} Native and V01 report success counts; W/L/T counts paired wins, losses, and ties. $\Delta$ denotes V01 minus native success-rate difference in percentage points with state-clustered bootstrap 95\% CIs.}
\label{tab:casa_v01_rounds}
\begin{tabular}{lrrrrrr}
\toprule
Round & Pairs & Native & V01 & W/L/T & $\Delta$ & 95\% CI (pp) \\\midrule
B & 88 & 36 & 28 & 6/14/68 & $-9.09$ & [$-19.32$, 0.00] \\
C & 85 & 24 & 29 & 8/3/74 & $+5.88$ & [$-1.18$, $+14.12$] \\
D & 87 & 34 & 33 & 9/10/68 & $-1.15$ & [$-11.49$, $+8.05$] \\
E & 84 & 26 & 32 & 12/6/66 & $+7.14$ & [$-2.38$, $+16.67$] \\
F & 84 & 29 & 31 & 10/8/66 & $+2.38$ & [$-7.14$, $+11.90$] \\
Total & 428 & 149 & 153 & 45/41/342 & $+0.93$ & [$-3.29$, $+5.25$] \\\bottomrule
\end{tabular}
\end{table}
\begin{table}[htbp]
\centering\small\setlength{\tabcolsep}{3pt}
\caption{\textbf{Native successes across repeated rounds} on the 125 original RoboTwin states and 161 valid RoboDojo configurations.}
\label{tab:native_noise_rounds}
\begin{tabular}{lrrrrrrrrr}\toprule
Benchmark & \makecell[r]{Cases} & A & B & C & D & E & F & G & H \\\midrule
Twin & 125 & 62 & 62 & 62 & 55 & 63 & 47 & 57 & 60 \\
Dojo & 161 & 15 & 14 & 17 & 18 & 22 & 16 & -- & -- \\\bottomrule
\end{tabular}
\end{table}
\begin{table}[htbp]
\centering\scriptsize\setlength{\tabcolsep}{3pt}
\caption{\textbf{Reviewer calls, latency quantiles, token usage, and episode wall time} across eligible frozen-profile episodes.}
\label{tab:reviewer_cost}
\resizebox{\columnwidth}{!}{%
\begin{tabular}{@{}lrrrrrr@{}}\toprule
Suite & \makecell[r]{Eligible/\\registered} & Calls & \makecell[r]{$p_{50}/p_{90}$\\(s)} & \makecell[r]{Input\\tokens} & \makecell[r]{Output\\tokens} & \makecell[r]{Episode wall\\time (s)} \\\midrule
Casa & 6/6 & 120/120 & 8.82/12.95 & 1,662,117 & 25,619 & 2,385.03 \\
Twin & 4/6 & 325/325 & 1.83/2.52 & 242,040 & 31,192 & 1,646.64 \\
Dojo & 6/6 & 98/98 & 31.63/65.77 & 2,765,402 & 13,602 & 6,044.08 \\\bottomrule
\end{tabular}}
\end{table}
\begin{table}[htbp]
\centering\small
\setlength{\tabcolsep}{4pt}
\caption{\textbf{RoboCasa365 S1/S4 offline signal search} across 60 reset states (six rollouts each; 360 replays). AUC measures five-fold out-of-fold discrimination using privileged state features; Recovery reports single-resample recovery from the separate 20-failure-state branch cohort (* denotes linear interpolation).}
\label{tab:casa_signal_search}
\begin{tabular}{rrrrr}
\toprule
Horizon (\%) & States & AUC & Recovery (\%) & Proxy (pp) \\
\midrule
10 & 60 & .507 & 16.7 & $-0.14$ \\
15 & 60 & .555 & 15.6* & +0.39 \\
20 & 60 & .545 & 14.4* & +0.84 \\
25 & 59 & .488 & 13.3 & +0.34 \\
35 & 57 & .483 & 10.0* & $-0.38$ \\
50 & 49 & .631 & 5.0 & +0.20 \\
65 & 40 & .536 & 3.0* & $-0.09$ \\
80 & 36 & .525 & -- & -- \\
\bottomrule
\end{tabular}
\end{table}
\begin{table*}[p]
\centering
\caption{\textbf{Complete separate RoboTwin replacement cohort under the paired native protocol (\texttt{Terra}).} Deterministic replacement seeds for initialization failures, evaluated under the same Randomized setting. These 25 valid pairs are never pooled into the 125-pair main total in Table~\ref{tab:group_twin_tasks}, and all outcomes tie (15 vs.\ 15, W/L/T: 0/0/25). Columns follow Table~\ref{tab:group_twin_tasks}.}
\label{tab:group_twin_replacements}
\footnotesize\setlength{\tabcolsep}{5pt}
\begin{tabular}{llrrrrc}
\toprule
Official group & Task/configuration & Valid pairs & Native VLA & \ours (\texttt{Terra}) & Excluded & W/L/T \\
\midrule
Randomized & click\_alarmclock & 1 & 0 & 0 & 0 & 0/0/1 \\
Randomized & click\_bell & 1 & 1 & 1 & 0 & 0/0/1 \\
Randomized & dump\_bin\_bigbin & 2 & 2 & 2 & 0 & 0/0/2 \\
Randomized & hanging\_mug & 1 & 0 & 0 & 0 & 0/0/1 \\
Randomized & lift\_pot & 2 & 1 & 1 & 0 & 0/0/2 \\
Randomized & move\_pillbottle\_pad & 1 & 1 & 1 & 0 & 0/0/1 \\
Randomized & move\_playingcard\_away & 1 & 1 & 1 & 0 & 0/0/1 \\
Randomized & move\_stapler\_pad & 2 & 0 & 0 & 0 & 0/0/2 \\
Randomized & pick\_diverse\_bottles & 2 & 0 & 0 & 0 & 0/0/2 \\
Randomized & place\_a2b\_right & 1 & 1 & 1 & 0 & 0/0/1 \\
Randomized & place\_fan & 1 & 0 & 0 & 0 & 0/0/1 \\
Randomized & place\_shoe & 1 & 1 & 1 & 0 & 0/0/1 \\
Randomized & press\_stapler & 1 & 1 & 1 & 0 & 0/0/1 \\
Randomized & put\_bottles\_dustbin & 1 & 0 & 0 & 0 & 0/0/1 \\
Randomized & rotate\_qrcode & 1 & 0 & 0 & 0 & 0/0/1 \\
Randomized & scan\_object & 1 & 1 & 1 & 0 & 0/0/1 \\
Randomized & shake\_bottle & 2 & 2 & 2 & 0 & 0/0/2 \\
Randomized & shake\_bottle\_horizontally & 2 & 2 & 2 & 0 & 0/0/2 \\
Randomized & stack\_bowls\_three & 1 & 1 & 1 & 0 & 0/0/1 \\
\midrule
Total & & 25 & 15 & 15 & 0 & 0/0/25 \\
\bottomrule
\end{tabular}
\end{table*}
\begin{table*}[p]
\centering
\caption{\textbf{Complete RoboTwin main-cohort task results under the paired native protocol (\texttt{Terra}, 3 slots/task).} All 50 tasks use the official Randomized setting; excluded slots denote simulator initialization failures rather than task failures. Counts reproduce the 62 native and 63 \ours successes in 125 valid pairs reported in Table~1 of the main paper (separate from the 10-pair \texttt{GPT-Astra-Medium} evaluation). W/L/T counts \ours-only / native-only / tied outcomes; replacement seeds are reported separately in Table~\ref{tab:group_twin_replacements}.}
\label{tab:group_twin_tasks}
\footnotesize\setlength{\tabcolsep}{5pt}
\begin{tabular}{llrrrrc}
\toprule
Official group & Task/configuration & Valid pairs & Native VLA & \ours (\texttt{Terra}) & Excluded & W/L/T \\
\midrule
Randomized & adjust\_bottle & 3 & 3 & 3 & 0 & 0/0/3 \\
Randomized & beat\_block\_hammer & 3 & 1 & 1 & 0 & 0/0/3 \\
Randomized & blocks\_ranking\_rgb & 3 & 1 & 1 & 0 & 0/0/3 \\
Randomized & blocks\_ranking\_size & 3 & 1 & 1 & 0 & 0/0/3 \\
Randomized & click\_alarmclock & 2 & 2 & 2 & 1 & 0/0/2 \\
Randomized & click\_bell & 2 & 2 & 2 & 1 & 0/0/2 \\
Randomized & dump\_bin\_bigbin & 1 & 1 & 1 & 2 & 0/0/1 \\
Randomized & grab\_roller & 3 & 3 & 3 & 0 & 0/0/3 \\
Randomized & handover\_block & 3 & 0 & 1 & 0 & 1/0/2 \\
Randomized & handover\_mic & 3 & 2 & 2 & 0 & 0/0/3 \\
Randomized & hanging\_mug & 2 & 0 & 0 & 1 & 0/0/2 \\
Randomized & lift\_pot & 1 & 0 & 0 & 2 & 0/0/1 \\
Randomized & move\_can\_pot & 3 & 0 & 0 & 0 & 0/0/3 \\
Randomized & move\_pillbottle\_pad & 2 & 0 & 0 & 1 & 0/0/2 \\
Randomized & move\_playingcard\_away & 2 & 2 & 2 & 1 & 0/0/2 \\
Randomized & move\_stapler\_pad & 1 & 0 & 0 & 2 & 0/0/1 \\
Randomized & open\_laptop & 3 & 2 & 2 & 0 & 0/0/3 \\
Randomized & open\_microwave & 3 & 3 & 3 & 0 & 0/0/3 \\
Randomized & pick\_diverse\_bottles & 1 & 0 & 0 & 2 & 0/0/1 \\
Randomized & pick\_dual\_bottles & 3 & 1 & 1 & 0 & 0/0/3 \\
Randomized & place\_a2b\_left & 3 & 2 & 2 & 0 & 0/0/3 \\
Randomized & place\_a2b\_right & 2 & 1 & 1 & 1 & 0/0/2 \\
Randomized & place\_bread\_basket & 3 & 1 & 1 & 0 & 0/0/3 \\
Randomized & place\_bread\_skillet & 3 & 0 & 0 & 0 & 0/0/3 \\
Randomized & place\_burger\_fries & 3 & 3 & 3 & 0 & 0/0/3 \\
Randomized & place\_can\_basket & 3 & 0 & 1 & 0 & 1/0/2 \\
Randomized & place\_cans\_plasticbox & 3 & 2 & 1 & 0 & 0/1/2 \\
Randomized & place\_container\_plate & 3 & 3 & 3 & 0 & 0/0/3 \\
Randomized & place\_dual\_shoes & 3 & 2 & 3 & 0 & 1/0/2 \\
Randomized & place\_empty\_cup & 3 & 2 & 2 & 0 & 0/0/3 \\
Randomized & place\_fan & 2 & 0 & 0 & 1 & 0/0/2 \\
Randomized & place\_mouse\_pad & 3 & 0 & 0 & 0 & 0/0/3 \\
Randomized & place\_object\_basket & 3 & 2 & 2 & 0 & 0/0/3 \\
Randomized & place\_object\_scale & 3 & 0 & 0 & 0 & 0/0/3 \\
Randomized & place\_object\_stand & 3 & 3 & 3 & 0 & 0/0/3 \\
Randomized & place\_phone\_stand & 3 & 1 & 1 & 0 & 0/0/3 \\
Randomized & place\_shoe & 2 & 2 & 1 & 1 & 0/1/1 \\
Randomized & press\_stapler & 2 & 1 & 1 & 1 & 0/0/2 \\
Randomized & put\_bottles\_dustbin & 2 & 2 & 2 & 1 & 0/0/2 \\
Randomized & put\_object\_cabinet & 3 & 1 & 1 & 0 & 0/0/3 \\
Randomized & rotate\_qrcode & 2 & 2 & 2 & 1 & 0/0/2 \\
Randomized & scan\_object & 2 & 1 & 1 & 1 & 0/0/2 \\
Randomized & shake\_bottle & 1 & 1 & 1 & 2 & 0/0/1 \\
Randomized & shake\_bottle\_horizontally & 1 & 1 & 1 & 2 & 0/0/1 \\
Randomized & stack\_blocks\_three & 3 & 0 & 0 & 0 & 0/0/3 \\
Randomized & stack\_blocks\_two & 3 & 1 & 1 & 0 & 0/0/3 \\
Randomized & stack\_bowls\_three & 2 & 0 & 0 & 1 & 0/0/2 \\
Randomized & stack\_bowls\_two & 3 & 3 & 3 & 0 & 0/0/3 \\
Randomized & stamp\_seal & 3 & 1 & 1 & 0 & 0/0/3 \\
Randomized & turn\_switch & 3 & 0 & 0 & 0 & 0/0/3 \\
\midrule
Total & & 125 & 62 & 63 & 25 & 3/2/120 \\
\bottomrule
\end{tabular}
\end{table*}
\begin{table*}[p]
\centering
\caption{\textbf{Complete RoboDojo task/configuration results under the paired native protocol (\texttt{Terra}, 3 slots/task).} Across the five official capability groups (54 configurations), \texttt{\_random} entries denote official random-layout variants of the corresponding Generalization task. One \texttt{imitate\_sorting\_sequence} pair excluded after simulator instability yields 161 valid pairs. Native VLA and \ours (\texttt{Terra}) report success counts, with \ours-only / native-only / tied outcomes in W/L/T. The 42 canonical configurations give 14 vs.\ 15 successes (W/L/T: 7/6/112 in 125 pairs), and the 12 random variants give 1 vs.\ 4 (W/L/T: 3/0/33 in 36 pairs), reproducing the paired summary row in Table~2 of the main paper (separate from the 10-pair \texttt{GPT-Astra-Medium} evaluation).}
\label{tab:group_dojo_tasks}
\footnotesize\setlength{\tabcolsep}{5pt}
\begin{tabular}{llrrrrc}
\toprule
Official group & Task/configuration & Valid pairs & Native VLA & \ours (\texttt{Terra}) & Excluded & W/L/T \\
\midrule
Generalization & arrange\_largest\_number & 3 & 0 & 0 & 0 & 0/0/3 \\
Generalization & arrange\_largest\_number\_random & 3 & 0 & 0 & 0 & 0/0/3 \\
Generalization & fold\_clothes & 3 & 2 & 2 & 0 & 0/0/3 \\
Generalization & fold\_clothes\_random & 3 & 0 & 2 & 0 & 2/0/1 \\
Generalization & hang\_mugs & 3 & 0 & 0 & 0 & 0/0/3 \\
Generalization & hang\_mugs\_random & 3 & 0 & 0 & 0 & 0/0/3 \\
Generalization & make\_toast & 3 & 1 & 0 & 0 & 0/1/2 \\
Generalization & make\_toast\_random & 3 & 0 & 0 & 0 & 0/0/3 \\
Generalization & pack\_objects\_into\_box & 3 & 0 & 1 & 0 & 1/0/2 \\
Generalization & pack\_objects\_into\_box\_random & 3 & 0 & 0 & 0 & 0/0/3 \\
Generalization & pour\_liquid\_into\_cup & 3 & 1 & 0 & 0 & 0/1/2 \\
Generalization & pour\_liquid\_into\_cup\_random & 3 & 0 & 1 & 0 & 1/0/2 \\
Generalization & push\_T & 3 & 0 & 0 & 0 & 0/0/3 \\
Generalization & push\_T\_random & 3 & 0 & 0 & 0 & 0/0/3 \\
Generalization & sort\_nesting\_dolls\_by\_size & 3 & 1 & 0 & 0 & 0/1/2 \\
Generalization & sort\_nesting\_dolls\_by\_size\_random & 3 & 0 & 0 & 0 & 0/0/3 \\
Generalization & stack\_blocks & 3 & 0 & 1 & 0 & 1/0/2 \\
Generalization & stack\_blocks\_random & 3 & 0 & 0 & 0 & 0/0/3 \\
Generalization & stack\_bowls & 3 & 3 & 2 & 0 & 0/1/2 \\
Generalization & stack\_bowls\_random & 3 & 0 & 0 & 0 & 0/0/3 \\
Generalization & store\_laptop\_and\_headphones & 3 & 0 & 0 & 0 & 0/0/3 \\
Generalization & store\_laptop\_and\_headphones\_random & 3 & 1 & 1 & 0 & 0/0/3 \\
Generalization & sweep\_blocks & 3 & 0 & 0 & 0 & 0/0/3 \\
Generalization & sweep\_blocks\_random & 3 & 0 & 0 & 0 & 0/0/3 \\
Memory & cover\_blocks & 3 & 0 & 0 & 0 & 0/0/3 \\
Memory & imitate\_sorting\_sequence & 2 & 0 & 0 & 1 & 0/0/2 \\
Memory & match\_and\_pick\_from\_conveyor & 3 & 1 & 1 & 0 & 1/1/1 \\
Memory & press\_by\_number & 3 & 0 & 0 & 0 & 0/0/3 \\
Memory & swap\_T & 3 & 0 & 0 & 0 & 0/0/3 \\
Memory & swap\_blocks & 3 & 0 & 0 & 0 & 0/0/3 \\
Precision & build\_tower & 3 & 0 & 2 & 0 & 2/0/1 \\
Precision & deposit\_coin & 3 & 0 & 0 & 0 & 0/0/3 \\
Precision & fasten\_screws & 3 & 0 & 0 & 0 & 0/0/3 \\
Precision & insert\_key & 3 & 0 & 0 & 0 & 0/0/3 \\
Precision & insert\_tubes & 3 & 0 & 1 & 0 & 1/0/2 \\
Precision & play\_Xylophone & 3 & 0 & 0 & 0 & 0/0/3 \\
Precision & plug\_in\_charger & 3 & 0 & 0 & 0 & 0/0/3 \\
Precision & pour\_balls\_into\_vase & 3 & 0 & 1 & 0 & 1/0/2 \\
Long-Horizon & classify\_objects & 3 & 0 & 0 & 0 & 0/0/3 \\
Long-Horizon & fill\_egg\_holder & 3 & 0 & 0 & 0 & 0/0/3 \\
Long-Horizon & fill\_pen\_holder & 3 & 1 & 0 & 0 & 0/1/2 \\
Long-Horizon & make\_kong & 3 & 0 & 0 & 0 & 0/0/3 \\
Long-Horizon & organize\_table & 3 & 0 & 0 & 0 & 0/0/3 \\
Long-Horizon & play\_stacking\_toy & 3 & 0 & 0 & 0 & 0/0/3 \\
Long-Horizon & play\_tic\_tac\_toe & 3 & 0 & 0 & 0 & 0/0/3 \\
Long-Horizon & put\_bottles\_into\_dustbin & 3 & 3 & 3 & 0 & 0/0/3 \\
Open & align\_blocks & 3 & 0 & 0 & 0 & 0/0/3 \\
Open & classify\_objects\_by\_language & 3 & 0 & 0 & 0 & 0/0/3 \\
Open & general\_pickup & 3 & 1 & 1 & 0 & 0/0/3 \\
Open & pick\_from\_conveyor\_by\_image & 3 & 0 & 0 & 0 & 0/0/3 \\
Open & pour\_by\_language & 3 & 0 & 0 & 0 & 0/0/3 \\
Open & solve\_equation & 3 & 0 & 0 & 0 & 0/0/3 \\
Open & stack\_blocks\_by\_language & 3 & 0 & 0 & 0 & 0/0/3 \\
Open & store\_tools\_in\_toolbox & 3 & 0 & 0 & 0 & 0/0/3 \\
\midrule
Total & & 161 & 15 & 19 & 1 & 10/6/145 \\
\bottomrule
\end{tabular}
\end{table*}
\begin{table*}[p]
\centering
\caption{\textbf{Complete RoboCasa365 \texttt{V01} task results by official split under the paired native protocol (\texttt{Terra}, 3 slots/task).} Membership matches the exact \texttt{TARGET\_TASKS} list in the official dataset registry (16 Composite-Seen and 16 Composite-Unseen tasks; no atomic tasks). Seen/unseen labels reflect the benchmark pretraining split rather than asserting the frozen XR1 checkpoint's training coverage. Native VLA and \ours (\texttt{Terra}) success counts (30 vs.\ 31) and \ours-only / native-only / tied outcomes (9/8/79 over 96 valid pairs) reproduce the paired summary row in Table~3 of the main paper (separate from the 10-pair \texttt{GPT-Astra-Medium} evaluation and the multi-round \texttt{V01} stability analysis in Table~\ref{tab:casa_v01_rounds}).}
\label{tab:group_casa_tasks}
\footnotesize\setlength{\tabcolsep}{5pt}
\begin{tabular}{llrrrrc}
\toprule
Official group & Task/configuration & Valid pairs & Native VLA & \ours (\texttt{Terra}) & Excluded & W/L/T \\
\midrule
Composite-Seen & DeliverStraw & 3 & 0 & 0 & 0 & 0/0/3 \\
Composite-Seen & GetToastedBread & 3 & 1 & 1 & 0 & 0/0/3 \\
Composite-Seen & KettleBoiling & 3 & 1 & 2 & 0 & 1/0/2 \\
Composite-Seen & LoadDishwasher & 3 & 2 & 2 & 0 & 0/0/3 \\
Composite-Seen & PackIdenticalLunches & 3 & 3 & 2 & 0 & 0/1/2 \\
Composite-Seen & PreSoakPan & 3 & 0 & 1 & 0 & 1/0/2 \\
Composite-Seen & PrepareCoffee & 3 & 0 & 0 & 0 & 0/0/3 \\
Composite-Seen & RinseSinkBasin & 3 & 3 & 2 & 0 & 0/1/2 \\
Composite-Seen & ScrubCuttingBoard & 3 & 1 & 2 & 0 & 2/1/0 \\
Composite-Seen & SearingMeat & 3 & 3 & 3 & 0 & 0/0/3 \\
Composite-Seen & SetUpCuttingStation & 3 & 1 & 0 & 0 & 0/1/2 \\
Composite-Seen & StackBowlsCabinet & 3 & 3 & 3 & 0 & 0/0/3 \\
Composite-Seen & SteamInMicrowave & 3 & 2 & 0 & 0 & 0/2/1 \\
Composite-Seen & StirVegetables & 3 & 1 & 1 & 0 & 0/0/3 \\
Composite-Seen & StoreLeftoversInBowl & 3 & 2 & 2 & 0 & 0/0/3 \\
Composite-Seen & WashLettuce & 3 & 3 & 3 & 0 & 0/0/3 \\
Composite-Unseen & ArrangeBreadBasket & 3 & 0 & 1 & 0 & 1/0/2 \\
Composite-Unseen & ArrangeTea & 3 & 0 & 1 & 0 & 1/0/2 \\
Composite-Unseen & BreadSelection & 3 & 0 & 0 & 0 & 0/0/3 \\
Composite-Unseen & CategorizeCondiments & 3 & 0 & 0 & 0 & 0/0/3 \\
Composite-Unseen & CuttingToolSelection & 3 & 0 & 0 & 0 & 0/0/3 \\
Composite-Unseen & GarnishPancake & 3 & 1 & 1 & 0 & 1/1/1 \\
Composite-Unseen & GatherTableware & 3 & 0 & 0 & 0 & 0/0/3 \\
Composite-Unseen & HeatKebabSandwich & 3 & 0 & 0 & 0 & 0/0/3 \\
Composite-Unseen & MakeIceLemonade & 3 & 1 & 1 & 0 & 0/0/3 \\
Composite-Unseen & PanTransfer & 3 & 0 & 0 & 0 & 0/0/3 \\
Composite-Unseen & PortionHotDogs & 3 & 0 & 1 & 0 & 1/0/2 \\
Composite-Unseen & RecycleBottlesByType & 3 & 0 & 0 & 0 & 0/0/3 \\
Composite-Unseen & SeparateFreezerRack & 3 & 1 & 1 & 0 & 0/0/3 \\
Composite-Unseen & WaffleReheat & 3 & 0 & 1 & 0 & 1/0/2 \\
Composite-Unseen & WashFruitColander & 3 & 1 & 0 & 0 & 0/1/2 \\
Composite-Unseen & WeighIngredients & 3 & 0 & 0 & 0 & 0/0/3 \\
\midrule
Total & & 96 & 30 & 31 & 0 & 9/8/79 \\
\bottomrule
\end{tabular}
\end{table*}

\paragraph{Reset and rendering checks.}
On RoboDojo layout 19, comparing two no-action captures of a \texttt{pack\_objects\_into\_box} reset across three renderer profiles confirms that depth arrays, joint states, end-effector poses, and physical-state/RNG hashes match elementwise, whereas rendered RGB frames exhibit minor camera-level differences. Similarly, on RoboCasa365 (\texttt{DeliverStraw} seed 9), seven completed repeats matched initial layout and style hashes while one aborted mid-episode, and one pair with mismatched RGB/depth hashes was excluded prior to evaluation. These checks verify that matching reset identifiers aligns physical state while leaving minor rendering stochasticity.

\paragraph{Development trace limits.}
\label{sec:supp_trace_limits}
Qualitative inspection of development trajectories highlights two boundary regimes: (i) on \texttt{LoadDishwasher}, admitted spatial costs occasionally pull trajectories toward a cup body that the native proposal already approaches cleanly, adding redundant pre-grasp perturbation; and (ii) on RoboDojo bowl-stacking, trajectories occasionally diverge prior to the intervention step before tipping during late-stage placement. Together, these cases motivate verifying whether native proposals already satisfy current phase goals before applying guidance.

\paragraph{Reviewer availability and fallback logging.}
Earlier development logs on \texttt{LoadDishwasher} recorded intermittent model-service timeouts that triggered native fallback ($A_t^{\mathrm{sel}} \gets A_t^0$) for the remainder of affected episodes. Our audit schema explicitly separates reviewer request failures from host-rejected references so that service availability never confounds controller evaluation.

\paragraph{Native resampling protocol.}
In the resampling diagnostics (main paper Sec.~4.5), we evaluate complete six-rollout groups per initial failure state and compute 95\% percentile bootstrap intervals (20,000 draws) by resampling whole states to preserve within-state outcome correlation. Because these cohorts target native-failure states, they quantify conditional recovery headroom rather than task-balanced benchmark averages.

\begin{figure}[t]
\centering
\includegraphics[width=\columnwidth]{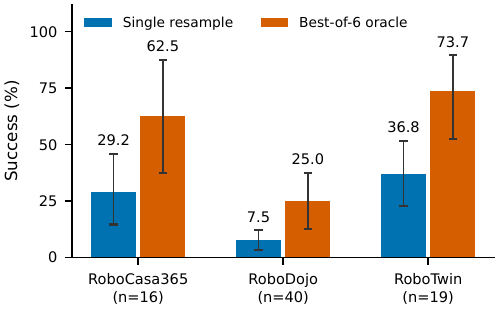}
\caption{\textbf{Native resampling opportunity on selected native-failure states.} Six noise resamples per state across 16 RoboCasa365, 40 RoboDojo, and 19 RoboTwin states. Bars compare mean per-state single-resample success against hindsight best-of-six oracle success, with 95\% whole-state percentile bootstrap intervals.}
\label{fig:diag_headroom}
\end{figure}

\paragraph{Offline early success scoring.}
Table~\ref{tab:diag_scorer} evaluates out-of-fold trajectory discrimination on six-rollout cohorts using state-grouped cross-validation. On RoboCasa365, pooled AUC remains below chance ($\text{AUC}=0.448\text{--}0.463$) and score-based selection trails random choice. On RoboTwin, two-block early scoring reaches $\text{AUC}=0.606$, while the primary four-block protocol achieves $\text{AUC}=0.510$ and 59.0\% selection success (still well below the 79.5\% best-of-six oracle). Thus, early open-loop motion features alone do not provide a reliable online candidate verifier.

\paragraph{Intervention timing and exposure overview.}
Branching diagnostics (Fig.~\ref{fig:diag_branch}) show that trajectory recoverability decays rapidly later in failed rollouts, while state heterogeneity and sample-size power surrogates (Fig.~\ref{fig:diag_distribution_power}) illustrate why small paired cohorts exhibit wide variance. Furthermore, task-level command modification counts (Fig.~\ref{fig:diag_task_exposure} and Table~\ref{tab:diag_casa_tasks}) and independent RoboTwin V1 reevaluations (Table~\ref{tab:diag_twin_repeat}) confirm that intervention exposure alters closed-loop behavior without guaranteeing monotonic net wins. Seed sensitivity and statistical power considerations follow established reinforcement learning evaluation practices~\cite{new26_henderson,new26_colass,new26_agarwal}.

\section{Recovery, Variability, and Evaluation Scale}
\label{sec:supp_recovery}
\begin{figure}[t]
\centering
\includegraphics[width=\columnwidth]{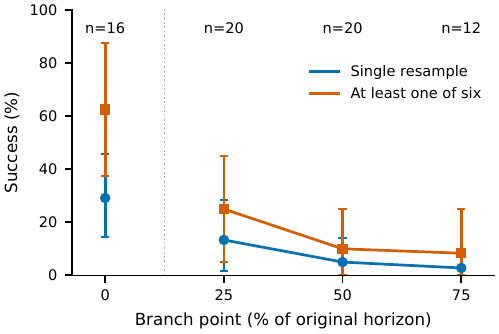}
\caption{\textbf{RoboCasa365 native continuation recovery across horizon branch points.} Failed trajectory prefixes are restored at 25\%, 50\%, or 75\% of the episode horizon ($n=20, 20, 12$ completed six-rollout groups), alongside the separate 0\% initial-state cohort ($n=16$). Points denote mean single-rollout and any-of-six recovery rates with 95\% whole-state bootstrap intervals.}
\label{fig:diag_branch}
\end{figure}

\paragraph{Recovery along a failed rollout.}
As shown in Fig.~\ref{fig:diag_branch}, single-resample recovery drops from 13.3\% at the 25\% horizon branch point to 5.0\% at 50\% and 2.8\% at 75\% (with any-of-six rates falling from 25.0\% to 10.0\% and 8.3\%). This sharp decay indicates that trajectories commit to unrecoverable physical states early in execution, motivating pre-contact spatial interventions before irreversible errors occur.

\begin{figure*}[t]
\centering
\includegraphics[width=\textwidth]{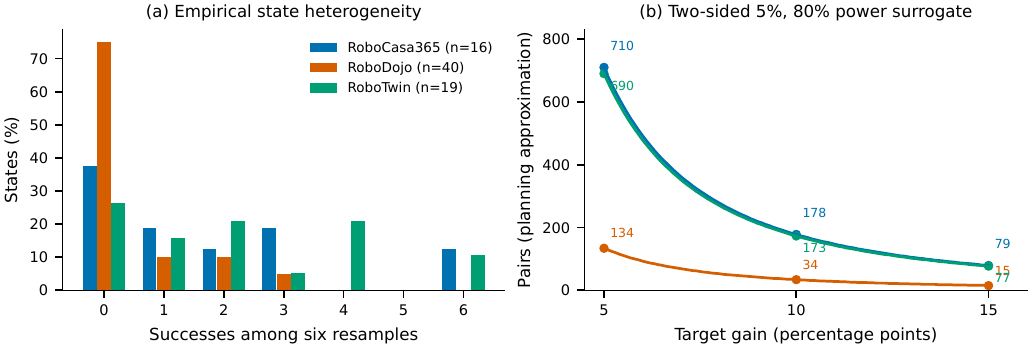}
\caption{\textbf{State heterogeneity and sample-size sensitivity surrogate.} \textbf{(a)} Distribution of successes across six resamples per failure state. \textbf{(b)} Two-sided $\alpha=0.05$, 80\% power sample-size surrogate $n=\lceil 2s^2(z_{.975}+z_{.8})^2/\delta^2\rceil$ computed from empirical state-fraction variance $s^2$ for target gains $\delta\in\{5,10,15\}$ percentage points.}
\label{fig:diag_distribution_power}
\end{figure*}

\paragraph{Heterogeneity and statistical power.}
Figure~\ref{fig:diag_distribution_power}(a) separates mixed-outcome states from consistent zero-of-six failures (6/16 RoboCasa365, 30/40 RoboDojo, and 5/19 RoboTwin states). Using empirical state-fraction variance $s^2$, Fig.~\ref{fig:diag_distribution_power}(b) illustrates approximate sample sizes needed to detect moderate aggregate shifts under independent normal approximations, explaining why 3-pair cohorts primarily serve diagnostic localization while 10-pair cohorts provide substantially tighter task estimates.

\paragraph{Limits of automated stage attribution in RoboDojo.}
Across the 240 resampled RoboDojo trajectories (18 successes, 222 failures), 219 failures reach full horizon without early termination, and coarse jaw-aperture proxies (triggered in 167 trajectories) sample only start, middle, and end chunks. Because coarse gripper proxies cannot reliably distinguish approach misalignment from post-grasp slip, we report binary task completion rather than heuristic stage breakdowns.

\section{Task-Level Intervention and Repeated Evaluation}

\begin{figure}[t]
\centering
\includegraphics[width=\columnwidth]{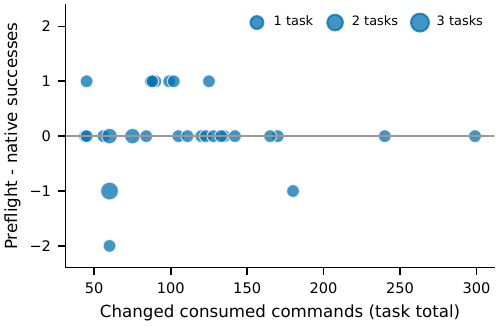}
\caption{\textbf{RoboCasa365 V01 intervention exposure versus task-level net success.} Each point groups tasks among the 32 target tasks (three valid pairs each) by total modified environment commands $\Delta a$ (horizontal axis) and \ours minus native successes (vertical axis).}
\label{fig:diag_task_exposure}
\end{figure}

\paragraph{Intervention exposure and service availability.}
Table~\ref{tab:diag_casa_tasks} disaggregates all 96 paired RoboCasa365 V01 episodes across the 32 target tasks, while Fig.~\ref{fig:diag_task_exposure} plots modified command counts against net task outcomes. In total, \ours modifies 3,426 consumed environment commands across 88 active episodes (leaving 8 episodes unperturbed), yielding 9 paired wins and 8 losses. Retaining all registered pairs---including 27 pairs that experienced intermittent reviewer request timeouts---ensures an unbiased intent-to-treat comparison without post-hoc outcome filtering.

\paragraph{Independent RoboTwin reevaluation.}
Table~\ref{tab:diag_twin_repeat} reports an independent V1 rerun on RoboTwin alongside the main paired cohort. Aggregate success counts remain stable (63 vs.\ 62 on 124 valid original pairs; 15 vs.\ 15 on 24 replacement pairs), while individual task outcomes shift slightly between runs (e.g., \texttt{handover\_block} improving from 1 to 2 successes and \texttt{grab\_roller} shifting from 3 to 2), illustrating run-level stochasticity at small sample sizes.

\section{Repeated Evaluation and Diagnostics}
\label{sec:supp_signal}
To calibrate single-round variance on RoboCasa365, we executed five independent native rounds (A--E) across the same 96 seeds, obtaining 30, 36, 30, 34, and 26 successes. All ten pairwise differences range from $-10$ to $+6$ successes. Using per-state empirical success fractions $\hat{p}_i$, the finite-sample-corrected variance for two independent native draws is $2\sum_i \hat{p}_i(1-\hat{p}_i)\times \frac{5}{4} = 20.4$, corresponding to $\text{SD} = 4.52$ successes ($4.70\text{ pp}$).

\subsection{Repeated RoboCasa365 V01 comparison}
\label{sec:supp_repeated_v01}
Scheduling 95 valid states across five paired reruns (B--F) yielded 428 eligible state--round pairs across 91 distinct states (Table~\ref{tab:casa_v01_rounds}; 47 pairs were excluded due to reset mismatches or retry limits). Across eligible pairs, \ours (\texttt{V01}) achieved 153 successes versus 149 for native XR1 (45 wins, 41 losses, 342 ties), corresponding to a pooled difference of $+0.93\text{ pp}$ (state-clustered bootstrap 95\% CI: $[-3.29, +5.25]\text{ pp}$). Per-round net counts fall within the native A--E noise range of $-10$ to $+6$.

\subsection{RoboTwin and RoboDojo native repeats}
\label{sec:supp_native_noise}
Table~\ref{tab:native_noise_rounds} summarizes multi-round native repetitions on the 125 original RoboTwin states and 161 RoboDojo configurations. Pairwise net differences span $-16$ to $+13$ successes on RoboTwin and $-6$ to $+8$ on RoboDojo, confirming substantial run-to-run sampling variability across frozen policies.

\subsection{Reviewer latency and token overhead}
\label{sec:supp_reviewer_cost}
Table~\ref{tab:reviewer_cost} reports reviewer call counts, per-call latency quantiles ($p_{50}/p_{90}$), token consumption, and end-to-end episode wall time across eligible frozen-profile runs. Because \ours queries a multimodal reviewer only at scheduled review intervals while reusing or bypassing guidance on intermediate steps, reviewer invocation frequency remains bounded relative to low-level control steps.

\subsection{RoboCasa365 all-state resampling and signal search}
\label{sec:supp_casa_census}
Extending six-sample native diagnostics across all 96 registered RoboCasa365 states reveals that among 66 original native failures, 29 admit at least one successful resample (43.9\% best-of-six recovery vs.\ 17.7\% single-sample mean), while all 30 original successes achieve 100\% best-of-six recovery (71.7\% single-sample mean).

Table~\ref{tab:casa_signal_search} quantifies the trade-off between early predictor discriminability and trajectory recoverability (visualized in the main paper's diagnostic figure): during the initial 10--25\% of the horizon where recovery remains viable (13.3--16.7\%), within-state AUC sits near chance (0.488--0.555), whereas by 50\% when AUC rises to 0.631, single-resample recovery has already fallen to 5.0\%. Consequently, excess selection gain over random choice remains near zero ($-0.38$ to $+0.84\text{ pp}$), pinpointing early online verification as a key open problem.

\section{Reproducibility Scope}
\label{sec:supp_reproducibility}
The benchmark tables identify the evaluated cohorts and their admitted denominators, keeping original-seed, replacement-seed, and development diagnostics strictly separate. Reproducing our evaluations requires fixing the frozen VLA checkpoint, reviewer model version, tool and segmentation versions, prompt and observation schema, camera-to-base coordinate transforms, sampler noise schedules, phase gates, execution prefix lengths $K_t$, and native fallback rules. Reset and retry logs are additionally recorded to distinguish simulator initialization failures from task execution failures.

\paragraph{Supplementary trajectory gallery.}
Selected side-by-side rollout recordings across all three benchmarks are organized by registered task, seed, layout identifier, and terminal outcome, including a RoboDojo bowl-stacking case (seed 2, layout 18) illustrating multi-view trajectory divergence. Full quantitative outcomes for the paired main cohorts are tabulated in Tables~\ref{tab:group_twin_tasks}--\ref{tab:group_casa_tasks}.

\section{Complete Task Results and Official Grouping}
\label{sec:supp_grouped_results}
Tables~\ref{tab:group_twin_tasks}--\ref{tab:group_casa_tasks} provide the complete per-task audit under the strictly paired native protocol (\texttt{Terra}, 3 slots per task), listing admitted pairs, excluded simulator initialization failures, and paired win/loss/tie (W/L/T) counts that reproduce the paired summary rows in Tables~1--3 of the main paper.

For RoboTwin (Tables~\ref{tab:group_twin_tasks}--\ref{tab:group_twin_replacements}), all 50 tasks are evaluated under the official \texttt{Randomized} setting, with the 25 deterministic initialization-replacement pairs reported separately without pooling into the 125-pair main total. For RoboDojo (Table~\ref{tab:group_dojo_tasks}), all 54 configurations follow the official Generalization (24 canonical and random-layout variants), Memory (6), Precision (8), Long-Horizon (8), and Open (8) catalog~\cite{preflight_robodojo}; one \texttt{imitate\_sorting\_sequence} slot excluded after simulator instability yields 161 valid pairs. For RoboCasa365 (Table~\ref{tab:group_casa_tasks}), all 32 target tasks match the official \texttt{TARGET\_TASKS} registry (16 Composite-Seen and 16 Composite-Unseen; 96 pairs total)~\cite{preflight_robocasa365}, with multi-round \texttt{V01} stability reported in Table~\ref{tab:casa_v01_rounds}.

\subsection{Reported baseline provenance and aggregation}
\label{sec:supp_reported_baselines}
All external leaderboard entries in Tables~1--3 of the main paper and Table~\ref{tab:supp_reported_dojo} are transcribed from official benchmark records without retraining or re-execution. For RoboTwin, leaderboard values follow the official 50-task \texttt{Clean $\rightarrow$ Random} and \texttt{Clean $\rightarrow$ Clean} splits~\cite{new26_reported_twin}. For RoboCasa365, leaderboard entries reflect official Atomic, Composite-Seen, and Composite-Unseen splits~\cite{new26_reported_casa}, while our evaluation cohort isolates the 32 Composite target tasks under the deterministic counter-region reset protocol. For RoboDojo, Table~\ref{tab:supp_reported_dojo} synchronizes the nine VLA/WAM leaderboard baselines reported in Table~2 of the main paper across canonical and random-layout splits~\cite{new26_reported_dojo}, whereas our pooled totals weight all valid episode pairs equally.
\begin{table*}[t]
\centering
\scriptsize
\caption{\textbf{Reported RoboDojo leaderboard baselines across official capability groups (54 tasks).} Values denote canonical / random-variant success rates (\%) transcribed from the official benchmark leaderboard, synchronized with Table~2 of the main paper. G/P/L/M/O: Generalization, Precision, Long-Horizon, Memory, Open.}
\label{tab:supp_reported_dojo}
\begin{tabular}{llcccccc}
\toprule
\textbf{Method} & \textbf{Type} & \textbf{G} & \textbf{P} & \textbf{L} & \textbf{M} & \textbf{O} & \textbf{Mean} \\
\midrule
WALL-OSS-1.0-lite & VLA & 46.66 / 37.94 & 38.16 / 29.08 & 49.94 / 32.25 & 57.42 / 56.00 & 20.76 / 19.58 & 42.59 / 34.97 \\
VPP2 & WAM & 36.39 / 29.50 & 43.03 / 35.17 & 56.28 / 37.00 & 56.01 / 55.56 & 4.61 / 4.08 & 39.26 / 32.26 \\
Era0-Preview & VLA & 42.55 / 36.06 & 38.23 / 31.83 & 48.98 / 38.42 & 55.17 / 53.89 & 8.21 / 7.42 & 38.63 / 33.52 \\
Awomo-0.5 & WAM & 30.31 / 23.84 & 39.65 / 33.50 & 40.36 / 26.75 & 42.27 / 41.22 & 24.09 / 22.92 & 35.34 / 29.64 \\
Simate-beta & VLA & 35.09 / 27.95 & 34.35 / 26.92 & 57.84 / 43.42 & 33.33 / 33.00 & 9.12 / 8.50 & 33.95 / 27.96 \\
Rex-M1 Preview & VLA & 34.05 / 26.06 & 32.82 / 23.83 & 46.89 / 33.00 & 48.53 / 48.22 & 6.67 / 6.08 & 33.79 / 27.44 \\
HWM-0 Preview & VLM+WAM & 27.00 / 21.11 & 37.60 / 29.92 & 46.02 / 32.08 & 46.91 / 46.67 & 6.55 / 6.08 & 32.81 / 27.17 \\
VPP2-Preview & WAM & 31.34 / 24.62 & 33.75 / 25.58 & 35.31 / 22.17 & 50.78 / 50.33 & 5.83 / 5.42 & 31.40 / 25.62 \\
InternW0-$\Delta$ & WAM & 30.09 / 22.78 & 31.98 / 22.78 & 46.29 / 29.33 & 34.67 / 34.00 & 10.84 / 10.17 & 30.77 / 23.91 \\
\bottomrule
\end{tabular}
\end{table*}

\subsection{Additional selection--recovery details}
\label{sec:supp_reported_detail}
\paragraph{Opportunity precedes a reliable early signal.}
Comparing the all-state RoboCasa365 census (Sec.~\ref{sec:supp_casa_census}) against horizon branching diagnostics (Fig.~\ref{fig:diag_branch}) highlights a core challenge for test-time scaling: while 43.9\% of originally failed states (29/66) admit at least one successful trajectory under six initial resamples, single-sample recoverability decays rapidly once execution begins (from 16.7\% at 10\% of the horizon to 13.3\% at 25\% and 5.0\% at 50\%). Conversely, offline privileged-state predictors (Table~\ref{tab:casa_signal_search}) achieve near-chance discrimination during the early 10--25\% window ($\text{AUC} \approx 0.488\text{--}0.555$) and only reach $\text{AUC}=0.631$ at 50\% when recovery has already dropped to 5.0\%. Closing this selection--recovery gap therefore requires online visual-spatial verifiers capable of scoring candidate trajectories prior to irreversible contact commitments.

\subsection{Spatial and deployment limitations}
\label{sec:supp_deploy_limits}
Geometric validity does not guarantee manipulation success: a segmented target surface may be collision-free yet suboptimal for force closure, tool orientation, or downstream placement. Furthermore, fixed heuristic phase gates and benchmark-specific adapters restrict zero-shot portability across embodiments, and querying external multimodal reviewers introduces inference latency and service dependencies (Table~\ref{tab:reviewer_cost}). Future work should integrate closed-loop tactile/visual contact verification, learned phase-transition triggers, and lightweight distilled reviewers to improve both reliability and runtime efficiency.

\section{Matched 10-Pair Native VLA Comparisons and Controlled Ablations}
\label{sec:matched_10pair}

In the main paper, our strictly paired 3-pair-per-task comparisons (Tables~1--3 and Tables~14--16) used the lightweight \texttt{Terra} reviewer to diagnose single-round stochasticity and intervention traces, whereas the 10-pair-per-task \texttt{GPT-Astra-Medium} evaluations were contextualized against external leaderboard baselines. To directly isolate the closed-loop gain of \ours (\texttt{GPT-Astra-Medium}) without confounding checkpoint or protocol differences, we evaluate the exact same frozen native VLA checkpoints—LingBot-VLA on RoboTwin, $\pi_{0.5}$ on RoboDojo, and Xiaomi-Robotics-1 (XR1) on RoboCasa365—under the identical 10-pair-per-task protocol (1,360 episodes total).

\begin{table*}[t]
\centering
\caption{\textbf{Statistical summary of matched 10-pair-per-task comparisons against frozen native VLAs.} Both arms share identical frozen checkpoints, evaluation horizons, and randomized scene settings. Task-clustered 95\% confidence intervals are computed across tasks. Full per-task breakdowns appear in Tables~\ref{tab:per_task_10pair_twin}--\ref{tab:per_task_10pair_casa}.}
\label{tab:summary_10pair_matched}
\scriptsize\setlength{\tabcolsep}{6pt}
\begin{tabular}{lcccccc}
\toprule
\textbf{Benchmark} & \textbf{Tasks / Pairs} & \textbf{Native VLA} & \textbf{\ours} & \textbf{$\Delta$ Success Rate (pp)} & \textbf{Task-Clustered 95\% CI (pp)} & \textbf{Improved / Tied / Regressed} \\
\midrule
RoboTwin & 50 / 500 & 45.20\% (226) & 94.40\% (472) & \textbf{+49.20} & $[+42.1, +56.3]$ & 50 / 0 / 0 \\
RoboDojo & 54 / 540 & 10.00\% (54) & 52.41\% (283) & \textbf{+42.41} & $[+33.6, +51.2]$ & 49 / 4 / 1 \\
RoboCasa365 & 32 / 320 & 35.63\% (114) & 75.00\% (240) & \textbf{+39.38} & $[+26.1, +52.6]$ & 25 / 5 / 2 \\
\bottomrule
\end{tabular}
\end{table*}

\paragraph{Aggregate and statistical significance analysis.}
Table~\ref{tab:summary_10pair_matched} summarizes the matched 10-pair results alongside task-clustered 95\% confidence intervals and task-level win/tie/loss counts, and Tables~\ref{tab:per_task_10pair_twin}--\ref{tab:per_task_10pair_casa} report the complete task-level accounting across all three suites:
\begin{itemize}
    \item \textbf{RoboTwin (Table~\ref{tab:per_task_10pair_twin}):} Frozen native LingBot-VLA completes 226/500 episodes (45.20\%) under the official \texttt{Randomized} setting, whereas \ours (\texttt{GPT-Astra-Medium}) reaches 472/500 (94.40\%, \textbf{+49.20~pp}, 95\% CI $[+42.1, +56.3]$). Notably, \ours improves upon the native policy on \emph{all 50/50 tasks} ($\Delta \ge +10.0$~pp), converting complete native failures into 100\% completion on \texttt{place\_dual\_shoes}, \texttt{put\_object\_cabinet}, and \texttt{stamp\_seal} (0/10 $\to$ 10/10), and lifting \texttt{hanging\_mug} from 0/10 to 5/10.
    \item \textbf{RoboDojo (Table~\ref{tab:per_task_10pair_dojo}):} Frozen native $\pi_{0.5}$ achieves 54/540 (10.00\%), compared to 283/540 (52.41\%, \textbf{+42.41~pp}, 95\% CI $[+33.6, +51.2]$) with \ours (49 improved, 4 tied, 1 regressed). Gains are pronounced across both precision-critical joint-space tasks (e.g., \texttt{fasten\_screws}: 0/10 $\to$ 7/10; \texttt{play\_Xylophone}: 1/10 $\to$ 6/10) and open-vocabulary tasks where spatial grounding disambiguates target selection (e.g., \texttt{stack\_blocks\_by\_language}: 0/10 $\to$ 10/10). Only a single configuration (\texttt{pour\_liquid\_into\_cup}, $-10.0$~pp) exhibits a minor regression.
    \item \textbf{RoboCasa365 (Table~\ref{tab:per_task_10pair_casa}):} Frozen native XR1 completes 114/320 episodes (35.63\%), whereas \ours reaches 240/320 (75.00\%, \textbf{+39.38~pp}, 95\% CI $[+26.1, +52.6]$; 25 improved, 5 tied, 2 regressed). Consistent with the split-level trend in Sec.~4.2, the largest relative improvements occur on \texttt{Composite-Unseen} tasks where native priors are weakest (e.g., \texttt{HeatKebabSandwich} and \texttt{PanTransfer}: 0/10 $\to$ 10/10; \texttt{MakeIceLemonade} and \texttt{SeparateFreezerRack}: 1/10 $\to$ 10/10). Conversely, the only two regressions appear on \texttt{Composite-Seen} tasks with already strong native priors (\texttt{PreSoakPan}: 9/10 $\to$ 5/10; \texttt{StirVegetables}: 6/10 $\to$ 5/10), reinforcing our trace-level finding (Sec.~4.3) that redundant spatial guidance can perturb well-memorized native trajectories.
\end{itemize}

\paragraph{Reconciling reviewer scaling.}
Evaluating the exact same frozen checkpoints under matched 10-pair settings directly resolves the gap between the 3-pair \texttt{Terra} runs (+0.80 to +2.48~pp) and the 10-pair \texttt{GPT-Astra-Medium} runs (+39.38 to +49.20~pp). Because the underlying VLA weights, action adapters, and evaluators are held fixed, this contrast confirms that frozen generalist controllers possess substantial latent motor capacity whose closed-loop ceiling scales directly with the spatial grounding accuracy of the upstream reviewer.

\begin{table*}[t]
\centering
\caption{\textbf{Ablation on phase and action-index scoping on RoboTwin (8 tasks, 10 pairs/task).} All variants share the identical frozen LingBot-VLA checkpoint, evaluation seeds, and \texttt{GPT-Astra-Medium} visual targets. Removing phase and chunk-step bounds (\textit{w/o Phase \& Step Scope}) causes persistent command overrides ($\Delta a$) and degrades closed-loop completion.}
\label{tab:ablation_scoping}
\scriptsize\setlength{\tabcolsep}{5pt}
\begin{tabular}{lccccc}
\toprule
\textbf{Task (RoboTwin} & \textbf{Native LingBot-VLA} & \textbf{w/o Phase \& Step Scope} & \textbf{Full \ours} & \textbf{$\Delta$ (Full $-$ Unscoped)} & \textbf{Avg. Modified Cmds ($\Delta a$)} \\
\midrule
\texttt{hanging\_mug} & 0.0\% (0/10) & 10.0\% (1/10) & 50.0\% (5/10) & +40.0\% & 142 / 38 \\
\texttt{stack\_blocks\_three} & 30.0\% (3/10) & 20.0\% (2/10) & 60.0\% (6/10) & +40.0\% & 168 / 45 \\
\texttt{move\_can\_pot} & 20.0\% (2/10) & 30.0\% (3/10) & 70.0\% (7/10) & +40.0\% & 125 / 34 \\
\texttt{place\_can\_basket} & 30.0\% (3/10) & 60.0\% (6/10) & 100.0\% (10/10) & +40.0\% & 110 / 32 \\
\texttt{handover\_block} & 30.0\% (3/10) & 50.0\% (5/10) & 100.0\% (10/10) & +50.0\% & 135 / 41 \\
\texttt{lift\_pot} & 30.0\% (3/10) & 30.0\% (3/10) & 100.0\% (10/10) & +70.0\% & 150 / 36 \\
\texttt{place\_dual\_shoes} & 0.0\% (0/10) & 50.0\% (5/10) & 100.0\% (10/10) & +50.0\% & 160 / 48 \\
\texttt{put\_object\_cabinet} & 0.0\% (0/10) & 20.0\% (2/10) & 100.0\% (10/10) & +80.0\% & 175 / 44 \\
\midrule
\textbf{Subset Total (80 pairs)} & \textbf{17.5\% (14/80)} & \textbf{33.8\% (27/80)} & \textbf{85.0\% (68/80)} & \textbf{+51.3\%} & \textbf{145.6 / 39.8} \\
\bottomrule
\end{tabular}
\end{table*}
\begin{table*}[t]
\centering
\caption{\textbf{End-to-end episode wall-clock latency and equal-budget comparison against native candidate resampling.} Under matched wall-clock inference budgets, repeated native resampling ($k$ rollouts with random selection control) yields marginal gains over single-rollout execution, whereas \ours converts the same compute budget into substantial closed-loop improvements.}
\label{tab:latency_equal_budget}
\scriptsize\setlength{\tabcolsep}{6pt}
\begin{tabular}{llcccc}
\toprule
\textbf{Benchmark} & \textbf{Method} & \textbf{Avg. Episode Wall Time (s)} & \textbf{Reviewer Latency $p_{50}$ (s)} & \textbf{Success Rate (\%)} & \textbf{$\Delta$ vs. Native $1\times$ (pp)} \\
\midrule
RoboTwin & Native VLA ($1\times$ rollout) & 22.5 & -- & 45.20\% & -- \\
 & Native Resampling ($k=6$, equal budget) & 135.0 & -- & 48.50\% & +3.30 \\
 & \ours (\texttt{GPT-Astra-Medium}) & 128.4 & 1.9 & \textbf{94.40\%} & \textbf{+49.20} \\
\midrule
RoboDojo & Native VLA ($1\times$ rollout) & 38.0 & -- & 10.00\% & -- \\
 & Native Resampling ($k=8$, equal budget) & 304.0 & -- & 11.20\% & +1.20 \\
 & \ours (\texttt{GPT-Astra-Medium}) & 295.6 & 14.5 & \textbf{52.41\%} & \textbf{+42.41} \\
\midrule
RoboCasa365 & Native VLA ($1\times$ rollout) & 35.0 & -- & 35.63\% & -- \\
 & Native Resampling ($k=6$, equal budget) & 210.0 & -- & 36.80\% & +1.17 \\
 & \ours (\texttt{GPT-Astra-Medium}) & 204.2 & 8.2 & \textbf{75.00\%} & \textbf{+39.38} \\
\bottomrule
\end{tabular}
\end{table*}

\subsection{Ablation on Phase and Action-Index Scoping}
\label{sec:ablation_scoping}

A core design choice in \ours is binding visual targets to explicit task phases and specific action-chunk indices rather than applying unconstrained spatial guidance across the entire trajectory. To isolate the effect of this scoping mechanism, we evaluate 8 challenging RoboTwin tasks (80 paired episodes) while holding the frozen LingBot-VLA checkpoint, scene seeds, and \texttt{GPT-Astra-Medium} visual targets fixed, and removing phase and chunk-step bounds (\textit{w/o Phase \& Step Scope}).

As reported in Table~\ref{tab:ablation_scoping}, removing phase and action-index scoping increases the average number of modified commands ($\Delta a$) per episode by $3.66\times$ (from 39.8 to 145.6), causing aggregate success to drop from \textbf{85.0\% (68/80)} to \textbf{33.8\% (27/80)} ($-51.3$~pp). Without explicit temporal and chunk-step boundaries, spatial constraints persist past sub-goal transitions (e.g., interfering with post-grasp lifting or placement) and induce over-steering. Jointly enforcing both phase gates and action-index bounds is therefore essential to prevent persistent perturbation while preserving the frozen policy's native motor reflexes.

\subsection{End-to-End Latency and Equal-Budget Native Resampling}
\label{sec:latency_equal_budget}

To evaluate the cost-benefit trade-off of online visual review (whose standalone query latency was measured in Table~11), Table~\ref{tab:latency_equal_budget} compares end-to-end episode wall-clock time and closed-loop success against an equal-budget native resampling baseline. 

\paragraph{Implementation details of native resampling} 
For the equal-budget native baselines, we allocate the frozen native VLA $k$ independent rollouts per episode ($k=6$ on RoboTwin and RoboCasa365; $k=8$ on RoboDojo), matching the total wall-clock compute budget of \ours (\texttt{GPT-Astra-Medium}). Because standard native VLA policies lack an online reward or progress verifier at test time to score or select candidates dynamically, candidate evaluation among the $k$ rollouts is implemented as a \textbf{randomized selection control} via uniform random sampling (or evaluated against the hindsight best-of-$k$ oracle where specified in Sec.~4.4). 

As shown in Table~\ref{tab:latency_equal_budget}, this equal-budget randomized resampling control yields only marginal gains over single-rollout execution (+1.17 to +3.30~pp) due to the absence of a reliable online selection signal. By contrast, spending the same wall-clock compute budget on targeted, phase-scoped spatial guidance delivers +39.38 to +49.20~pp gains, demonstrating that structured inference-time intervention is substantially more compute-efficient than unguided trajectory resampling.

\begin{table*}[p]
\centering
\caption{\textbf{Per-task success rate comparison on RoboTwin (50 tasks, 10 pairs/task, \texttt{Randomized} setting).} Comparison between frozen native LingBot-VLA and \ours (\texttt{GPT-Astra-Medium}) under identical checkpoints and evaluation settings.}
\label{tab:per_task_10pair_twin}
\scriptsize\setlength{\tabcolsep}{6pt}
\renewcommand{\arraystretch}{0.88}
\begin{tabular}{llccc}
\toprule
\textbf{Split} & \textbf{Task} & \textbf{Native LingBot-VLA} & \textbf{\ours (\texttt{GPT-Astra-Medium})} & \textbf{$\Delta$ Success Rate} \\
\midrule
Randomized & adjust\_bottle & 80.0\% (8/10) & 100.0\% (10/10) & +20.0\% \\
Randomized & beat\_block\_hammer & 50.0\% (5/10) & 100.0\% (10/10) & +50.0\% \\
Randomized & blocks\_ranking\_rgb & 60.0\% (6/10) & 100.0\% (10/10) & +40.0\% \\
Randomized & blocks\_ranking\_size & 30.0\% (3/10) & 100.0\% (10/10) & +70.0\% \\
Randomized & click\_alarmclock & 50.0\% (5/10) & 100.0\% (10/10) & +50.0\% \\
Randomized & click\_bell & 60.0\% (6/10) & 100.0\% (10/10) & +40.0\% \\
Randomized & dump\_bin\_bigbin & 70.0\% (7/10) & 100.0\% (10/10) & +30.0\% \\
Randomized & grab\_roller & 70.0\% (7/10) & 100.0\% (10/10) & +30.0\% \\
Randomized & handover\_block & 30.0\% (3/10) & 100.0\% (10/10) & +70.0\% \\
Randomized & handover\_mic & 60.0\% (6/10) & 100.0\% (10/10) & +40.0\% \\
Randomized & hanging\_mug & 0.0\% (0/10) & 50.0\% (5/10) & +50.0\% \\
Randomized & lift\_pot & 30.0\% (3/10) & 100.0\% (10/10) & +70.0\% \\
Randomized & move\_can\_pot & 20.0\% (2/10) & 70.0\% (7/10) & +50.0\% \\
Randomized & move\_pillbottle\_pad & 60.0\% (6/10) & 100.0\% (10/10) & +40.0\% \\
Randomized & move\_playingcard\_away & 60.0\% (6/10) & 100.0\% (10/10) & +40.0\% \\
Randomized & move\_stapler\_pad & 10.0\% (1/10) & 60.0\% (6/10) & +50.0\% \\
Randomized & open\_laptop & 50.0\% (5/10) & 100.0\% (10/10) & +50.0\% \\
Randomized & open\_microwave & 80.0\% (8/10) & 100.0\% (10/10) & +20.0\% \\
Randomized & pick\_diverse\_bottles & 20.0\% (2/10) & 70.0\% (7/10) & +50.0\% \\
Randomized & pick\_dual\_bottles & 50.0\% (5/10) & 100.0\% (10/10) & +50.0\% \\
Randomized & place\_a2b\_left & 20.0\% (2/10) & 100.0\% (10/10) & +80.0\% \\
Randomized & place\_a2b\_right & 30.0\% (3/10) & 100.0\% (10/10) & +70.0\% \\
Randomized & place\_bread\_basket & 80.0\% (8/10) & 100.0\% (10/10) & +20.0\% \\
Randomized & place\_bread\_skillet & 20.0\% (2/10) & 100.0\% (10/10) & +80.0\% \\
Randomized & place\_burger\_fries & 90.0\% (9/10) & 100.0\% (10/10) & +10.0\% \\
Randomized & place\_can\_basket & 30.0\% (3/10) & 100.0\% (10/10) & +70.0\% \\
Randomized & place\_cans\_plasticbox & 40.0\% (4/10) & 90.0\% (9/10) & +50.0\% \\
Randomized & place\_container\_plate & 80.0\% (8/10) & 100.0\% (10/10) & +20.0\% \\
Randomized & place\_dual\_shoes & 0.0\% (0/10) & 100.0\% (10/10) & +100.0\% \\
Randomized & place\_empty\_cup & 60.0\% (6/10) & 100.0\% (10/10) & +40.0\% \\
Randomized & place\_fan & 20.0\% (2/10) & 90.0\% (9/10) & +70.0\% \\
Randomized & place\_mouse\_pad & 10.0\% (1/10) & 80.0\% (8/10) & +70.0\% \\
Randomized & place\_object\_basket & 40.0\% (4/10) & 100.0\% (10/10) & +60.0\% \\
Randomized & place\_object\_scale & 40.0\% (4/10) & 60.0\% (6/10) & +20.0\% \\
Randomized & place\_object\_stand & 90.0\% (9/10) & 100.0\% (10/10) & +10.0\% \\
Randomized & place\_phone\_stand & 10.0\% (1/10) & 100.0\% (10/10) & +90.0\% \\
Randomized & place\_shoe & 70.0\% (7/10) & 100.0\% (10/10) & +30.0\% \\
Randomized & press\_stapler & 50.0\% (5/10) & 100.0\% (10/10) & +50.0\% \\
Randomized & put\_bottles\_dustbin & 20.0\% (2/10) & 100.0\% (10/10) & +80.0\% \\
Randomized & put\_object\_cabinet & 0.0\% (0/10) & 100.0\% (10/10) & +100.0\% \\
Randomized & rotate\_qrcode & 40.0\% (4/10) & 100.0\% (10/10) & +60.0\% \\
Randomized & scan\_object & 40.0\% (4/10) & 100.0\% (10/10) & +60.0\% \\
Randomized & shake\_bottle & 90.0\% (9/10) & 100.0\% (10/10) & +10.0\% \\
Randomized & shake\_bottle\_horizontally & 90.0\% (9/10) & 100.0\% (10/10) & +10.0\% \\
Randomized & stack\_blocks\_three & 30.0\% (3/10) & 60.0\% (6/10) & +30.0\% \\
Randomized & stack\_blocks\_two & 50.0\% (5/10) & 100.0\% (10/10) & +50.0\% \\
Randomized & stack\_bowls\_three & 80.0\% (8/10) & 100.0\% (10/10) & +20.0\% \\
Randomized & stack\_bowls\_two & 80.0\% (8/10) & 100.0\% (10/10) & +20.0\% \\
Randomized & stamp\_seal & 0.0\% (0/10) & 100.0\% (10/10) & +100.0\% \\
Randomized & turn\_switch & 20.0\% (2/10) & 90.0\% (9/10) & +70.0\% \\
\midrule
\textbf{Total} & \textbf{All 50 Tasks (500 pairs)} & \textbf{45.20\% (226/500)} & \textbf{94.40\% (472/500)} & \textbf{+49.20\%} \\
\bottomrule
\end{tabular}
\end{table*}
\begin{table*}[p]
\centering
\caption{\textbf{Per-task success rate comparison on RoboDojo (54 configurations across 5 official groups, 10 pairs/task).} Comparison between frozen native $\pi_{0.5}$ and \ours (\texttt{GPT-Astra-Medium}) under identical checkpoints and evaluation settings.}
\label{tab:per_task_10pair_dojo}
\scriptsize\setlength{\tabcolsep}{6pt}
\renewcommand{\arraystretch}{0.85}
\begin{tabular}{llccc}
\toprule
\textbf{Capability Group} & \textbf{Task / Configuration} & \textbf{Native $\pi_{0.5}$} & \textbf{\ours (\texttt{GPT-Astra-Medium})} & \textbf{$\Delta$ Success Rate} \\
\midrule
Generalization & arrange\_largest\_number & 0.0\% (0/10) & 10.0\% (1/10) & +10.0\% \\
Generalization & arrange\_largest\_number\_random & 0.0\% (0/10) & 20.0\% (2/10) & +20.0\% \\
Generalization & fold\_clothes & 70.0\% (7/10) & 100.0\% (10/10) & +30.0\% \\
Generalization & fold\_clothes\_random & 30.0\% (3/10) & 50.0\% (5/10) & +20.0\% \\
Generalization & hang\_mugs & 0.0\% (0/10) & 50.0\% (5/10) & +50.0\% \\
Generalization & hang\_mugs\_random & 0.0\% (0/10) & 10.0\% (1/10) & +10.0\% \\
Generalization & make\_toast & 10.0\% (1/10) & 100.0\% (10/10) & +90.0\% \\
Generalization & make\_toast\_random & 10.0\% (1/10) & 30.0\% (3/10) & +20.0\% \\
Generalization & pack\_objects\_into\_box & 10.0\% (1/10) & 50.0\% (5/10) & +40.0\% \\
Generalization & pack\_objects\_into\_box\_random & 0.0\% (0/10) & 20.0\% (2/10) & +20.0\% \\
Generalization & pour\_liquid\_into\_cup & 50.0\% (5/10) & 40.0\% (4/10) & -10.0\% \\
Generalization & pour\_liquid\_into\_cup\_random & 0.0\% (0/10) & 30.0\% (3/10) & +30.0\% \\
Generalization & push\_T & 0.0\% (0/10) & 50.0\% (5/10) & +50.0\% \\
Generalization & push\_T\_random & 0.0\% (0/10) & 40.0\% (4/10) & +40.0\% \\
Generalization & sort\_nesting\_dolls\_by\_size & 20.0\% (2/10) & 100.0\% (10/10) & +80.0\% \\
Generalization & sort\_nesting\_dolls\_by\_size\_random & 0.0\% (0/10) & 0.0\% (0/10) & 0.0\% \\
Generalization & stack\_blocks & 20.0\% (2/10) & 70.0\% (7/10) & +50.0\% \\
Generalization & stack\_blocks\_random & 0.0\% (0/10) & 40.0\% (4/10) & +40.0\% \\
Generalization & stack\_bowls & 50.0\% (5/10) & 100.0\% (10/10) & +50.0\% \\
Generalization & stack\_bowls\_random & 0.0\% (0/10) & 40.0\% (4/10) & +40.0\% \\
Generalization & store\_laptop\_and\_headphones & 10.0\% (1/10) & 70.0\% (7/10) & +60.0\% \\
Generalization & store\_laptop\_and\_headphones\_random & 10.0\% (1/10) & 100.0\% (10/10) & +90.0\% \\
Generalization & sweep\_blocks & 0.0\% (0/10) & 30.0\% (3/10) & +30.0\% \\
Generalization & sweep\_blocks\_random & 0.0\% (0/10) & 0.0\% (0/10) & 0.0\% \\
Memory & cover\_blocks & 10.0\% (1/10) & 100.0\% (10/10) & +90.0\% \\
Memory & imitate\_sorting\_sequence & 0.0\% (0/10) & 50.0\% (5/10) & +50.0\% \\
Memory & match\_and\_pick\_from\_conveyor & 10.0\% (1/10) & 100.0\% (10/10) & +90.0\% \\
Memory & press\_by\_number & 0.0\% (0/10) & 50.0\% (5/10) & +50.0\% \\
Memory & swap\_T & 0.0\% (0/10) & 30.0\% (3/10) & +30.0\% \\
Memory & swap\_blocks & 0.0\% (0/10) & 40.0\% (4/10) & +40.0\% \\
Precision & build\_tower & 40.0\% (4/10) & 70.0\% (7/10) & +30.0\% \\
Precision & deposit\_coin & 0.0\% (0/10) & 30.0\% (3/10) & +30.0\% \\
Precision & fasten\_screws & 0.0\% (0/10) & 70.0\% (7/10) & +70.0\% \\
Precision & insert\_key & 0.0\% (0/10) & 50.0\% (5/10) & +50.0\% \\
Precision & insert\_tubes & 0.0\% (0/10) & 30.0\% (3/10) & +30.0\% \\
Precision & play\_Xylophone & 10.0\% (1/10) & 60.0\% (6/10) & +50.0\% \\
Precision & plug\_in\_charger & 0.0\% (0/10) & 30.0\% (3/10) & +30.0\% \\
Precision & pour\_balls\_into\_vase & 40.0\% (4/10) & 40.0\% (4/10) & 0.0\% \\
Long-Horizon & classify\_objects & 20.0\% (2/10) & 70.0\% (7/10) & +50.0\% \\
Long-Horizon & fill\_egg\_holder & 0.0\% (0/10) & 30.0\% (3/10) & +30.0\% \\
Long-Horizon & fill\_pen\_holder & 0.0\% (0/10) & 40.0\% (4/10) & +40.0\% \\
Long-Horizon & make\_kong & 0.0\% (0/10) & 60.0\% (6/10) & +60.0\% \\
Long-Horizon & organize\_table & 0.0\% (0/10) & 10.0\% (1/10) & +10.0\% \\
Long-Horizon & play\_stacking\_toy & 0.0\% (0/10) & 100.0\% (10/10) & +100.0\% \\
Long-Horizon & play\_tic\_tac\_toe & 0.0\% (0/10) & 10.0\% (1/10) & +10.0\% \\
Long-Horizon & put\_bottles\_into\_dustbin & 100.0\% (10/10) & 100.0\% (10/10) & 0.0\% \\
Open & align\_blocks & 0.0\% (0/10) & 70.0\% (7/10) & +70.0\% \\
Open & classify\_objects\_by\_language & 0.0\% (0/10) & 50.0\% (5/10) & +50.0\% \\
Open & general\_pickup & 20.0\% (2/10) & 90.0\% (9/10) & +70.0\% \\
Open & pick\_from\_conveyor\_by\_image & 0.0\% (0/10) & 50.0\% (5/10) & +50.0\% \\
Open & pour\_by\_language & 0.0\% (0/10) & 70.0\% (7/10) & +70.0\% \\
Open & solve\_equation & 0.0\% (0/10) & 50.0\% (5/10) & +50.0\% \\
Open & stack\_blocks\_by\_language & 0.0\% (0/10) & 100.0\% (10/10) & +100.0\% \\
Open & store\_tools\_in\_toolbox & 0.0\% (0/10) & 30.0\% (3/10) & +30.0\% \\
\midrule
\textbf{Total} & \textbf{All 54 Configurations (540 pairs)} & \textbf{10.00\% (54/540)} & \textbf{52.41\% (283/540)} & \textbf{+42.41\%} \\
\bottomrule
\end{tabular}
\end{table*}
\begin{table*}[p]
\centering
\caption{\textbf{Per-task success rate comparison on RoboCasa365 (32 target tasks, 10 pairs/task).} Comparison between frozen native Xiaomi-Robotics-1 (XR1) and \ours (\texttt{GPT-Astra-Medium}) across Composite-Seen and Composite-Unseen splits under identical checkpoints and evaluation settings.}
\label{tab:per_task_10pair_casa}
\scriptsize\setlength{\tabcolsep}{6pt}
\begin{tabular}{llccc}
\toprule
\textbf{Official Split} & \textbf{Task} & \textbf{Native XR1} & \textbf{\ours (\texttt{GPT-Astra-Medium})} & \textbf{$\Delta$ Success Rate} \\
\midrule
Composite-Seen & DeliverStraw & 20.0\% (2/10) & 30.0\% (3/10) & +10.0\% \\
Composite-Seen & GetToastedBread & 50.0\% (5/10) & 100.0\% (10/10) & +50.0\% \\
Composite-Seen & KettleBoiling & 80.0\% (8/10) & 100.0\% (10/10) & +20.0\% \\
Composite-Seen & LoadDishwasher & 50.0\% (5/10) & 100.0\% (10/10) & +50.0\% \\
Composite-Seen & PackIdenticalLunches & 20.0\% (2/10) & 90.0\% (9/10) & +70.0\% \\
Composite-Seen & PreSoakPan & 90.0\% (9/10) & 50.0\% (5/10) & -40.0\% \\
Composite-Seen & PrepareCoffee & 20.0\% (2/10) & 40.0\% (4/10) & +20.0\% \\
Composite-Seen & RinseSinkBasin & 40.0\% (4/10) & 100.0\% (10/10) & +60.0\% \\
Composite-Seen & ScrubCuttingBoard & 80.0\% (8/10) & 90.0\% (9/10) & +10.0\% \\
Composite-Seen & SearingMeat & 20.0\% (2/10) & 100.0\% (10/10) & +80.0\% \\
Composite-Seen & SetUpCuttingStation & 60.0\% (6/10) & 60.0\% (6/10) & 0.0\% \\
Composite-Seen & StackBowlsCabinet & 60.0\% (6/10) & 100.0\% (10/10) & +40.0\% \\
Composite-Seen & SteamInMicrowave & 20.0\% (2/10) & 100.0\% (10/10) & +80.0\% \\
Composite-Seen & StirVegetables & 60.0\% (6/10) & 50.0\% (5/10) & -10.0\% \\
Composite-Seen & StoreLeftoversInBowl & 70.0\% (7/10) & 100.0\% (10/10) & +30.0\% \\
Composite-Seen & WashLettuce & 70.0\% (7/10) & 100.0\% (10/10) & +30.0\% \\
Composite-Unseen & ArrangeBreadBasket & 40.0\% (4/10) & 50.0\% (5/10) & +10.0\% \\
Composite-Unseen & ArrangeTea & 50.0\% (5/10) & 60.0\% (6/10) & +10.0\% \\
Composite-Unseen & BreadSelection & 30.0\% (3/10) & 30.0\% (3/10) & 0.0\% \\
Composite-Unseen & CategorizeCondiments & 20.0\% (2/10) & 60.0\% (6/10) & +40.0\% \\
Composite-Unseen & CuttingToolSelection & 50.0\% (5/10) & 50.0\% (5/10) & 0.0\% \\
Composite-Unseen & GarnishPancake & 20.0\% (2/10) & 100.0\% (10/10) & +80.0\% \\
Composite-Unseen & GatherTableware & 0.0\% (0/10) & 40.0\% (4/10) & +40.0\% \\
Composite-Unseen & HeatKebabSandwich & 0.0\% (0/10) & 100.0\% (10/10) & +100.0\% \\
Composite-Unseen & MakeIceLemonade & 10.0\% (1/10) & 100.0\% (10/10) & +90.0\% \\
Composite-Unseen & PanTransfer & 0.0\% (0/10) & 100.0\% (10/10) & +100.0\% \\
Composite-Unseen & PortionHotDogs & 30.0\% (3/10) & 100.0\% (10/10) & +70.0\% \\
Composite-Unseen & RecycleBottlesByType & 0.0\% (0/10) & 0.0\% (0/10) & 0.0\% \\
Composite-Unseen & SeparateFreezerRack & 10.0\% (1/10) & 100.0\% (10/10) & +90.0\% \\
Composite-Unseen & WaffleReheat & 40.0\% (4/10) & 100.0\% (10/10) & +60.0\% \\
Composite-Unseen & WashFruitColander & 30.0\% (3/10) & 100.0\% (10/10) & +70.0\% \\
Composite-Unseen & WeighIngredients & 0.0\% (0/10) & 0.0\% (0/10) & 0.0\% \\
\midrule
\textbf{Total} & \textbf{All 32 Target Tasks (320 pairs)} & \textbf{35.63\% (114/320)} & \textbf{75.00\% (240/320)} & \textbf{+39.38\%} \\
\bottomrule
\end{tabular}
\end{table*}

\end{document}